%% file: 00.main.tex
\documentclass[11pt,a4paper]{article}
\usepackage{times,latexsym}
\usepackage{url}
\usepackage[T1]{fontenc}

\usepackage[acceptedWithA]{tacl2021v1}

\usepackage{xspace,mfirstuc,tabulary}

\newif\iftaclinstructions
\taclinstructionsfalse %
\iftaclinstructions
\renewcommand{\confidential}{}
\renewcommand{\anonsubtext}{(No author info supplied here, for consistency with
TACL-submission anonymization requirements)}
\newcommand{\instr}
\fi

\iftaclpubformat %

\else

\fi

\usepackage{microtype}
\usepackage{inconsolata}
\usepackage{graphicx}
\usepackage{xcolor}
\usepackage{hyperref}
\usepackage{xurl}  %
\usepackage{booktabs}
\usepackage{colortbl}
\usepackage{makecell}

\usepackage{amsmath}
\usepackage{amsfonts}
\usepackage{bm}
\usepackage{amssymb}
\usepackage{amsthm}
\usepackage{mathtools}
\usepackage{stmaryrd}
\usepackage{bbm}

\usepackage[ruled]{algorithm2e}
\DontPrintSemicolon

\usepackage{tikz}
\usepackage{pgfplots}
\pgfplotsset{compat=1.18}
\usetikzlibrary{math, calc, positioning, intersections, fit, matrix, datavisualization, patterns.meta, decorations.pathreplacing, decorations.markings, arrows.meta, shapes.geometric, pgfplots.groupplots, shapes.misc, patterns}
\usepgfplotslibrary{fillbetween}
\tikzset{>=latex}
\definecolor{figtarget}{RGB}{0,110,184}
\definecolor{figdraft}{RGB}{232,125,20}
\definecolor{figaccepted}{RGB}{0,140,75}
\definecolor{figrejected}{RGB}{190,45,35}
\colorlet{oursrow}{figdraft!10}  %
\colorlet{oursborder}{figdraft!45}  %
\definecolor{methodeagletwo}{HTML}{86ACD6}
\definecolor{methodeaglethree}{HTML}{36689C}
\definecolor{methodsps}{HTML}{5A9B6E}
\definecolor{methodpld}{HTML}{9A6DB0}
\definecolor{methodsamd}{HTML}{CDA64B}
\definecolor{methodours}{HTML}{D05A33}
\definecolor{ablationnorejected}{HTML}{2E7377}
\definecolor{ablationonequeue}{HTML}{C084AE}
\pgfdeclarelayer{background}
\pgfsetlayers{background, main}

\input{math_commands}

\title{Just-in-Time Speculative Decoding}

\author{
  Ayoub Hammal$^1$ 
  \qquad
  Pierre Zweigenbaum$^1$
  \qquad
  Caio Corro$^2$
  \\
  $^1$Université Paris-Saclay, CNRS, LISN
  \\
  $^2$INSA Rennes, IRISA, CNRS, Université de Rennes
  \\
  \texttt{\{ayoub.hammal,pz\}@lisn.fr} \qquad
  \texttt{caio.corro@irisa.fr}
}

\date{}

\begin{document}

\maketitle
\begin{abstract}
    Speculative decoding accelerates generation from large language models (LLMs) by using a draft model that iteratively proposes continuations that can be verified in parallel by the target model.
    State-of-the-art draft models are trained offline for a specific target model.

    In this work, we introduce just-in-time speculative decoding,
    a novel approach to accelerate generation where the draft model is learned online during generation.
    Our method fits a kernel regression model on hidden representations of the target LLM.
    After each verification step,
    our draft model can be updated efficiently using the exact closed-form solution of the online training objective.
    \emph{Our approach requires no offline training and can be applied to any target model off-the-shelf.}
    
    On seven LLMs from $0.6$B to $70$B parameters, our method speeds up generation by $2.0\times$ to $2.7\times$, outperforming other training-free methods while being competitive with trained draft models.
\end{abstract}

\input{01.introduction}
\input{02.background}
\input{03.method}
\input{04.optimization}
\input{05.related_work}
\input{06.experiments}
\input{07.conclusion}

\bibliography{references}
\bibliographystyle{acl_natbib}

\appendix

\input{99.appendix}

\end{document}

%% file: math_commands.tex
\def\eqref#1{equation~\ref{#1}}

\def\1{\bm{1}}

\def\vzero{{\bm{0}}}

\def\va{{\bm{a}}}

\def\vd{{\bm{d}}}

\def\vf{{\bm{f}}}

\def\vh{{\bm{h}}}

\def\vv{{\bm{v}}}
\def\vw{{\bm{w}}}
\def\vx{{\bm{x}}}
\def\vy{{\bm{y}}}
\def\vz{{\bm{z}}}

\def\eva{{a}}

\def\evx{{x}}
\def\evy{{y}}

\def\mA{{\bm{A}}}
\def\mB{{\bm{B}}}
\def\mC{{\bm{C}}}
\def\mD{{\bm{D}}}
\def\mE{{\bm{E}}}

\def\mG{{\bm{G}}}
\def\mH{{\bm{H}}}
\def\mI{{\bm{I}}}

\def\mK{{\bm{K}}}

\def\mM{{\bm{M}}}

\def\mP{{\bm{P}}}

\def\mT{{\bm{T}}}
\def\mU{{\bm{U}}}

\def\mW{{\bm{W}}}

\def\mZ{{\bm{Z}}}

\def\mPhi{{\bm{\Phi}}}

\DeclareMathAlphabet{\mathsfit}{\encodingdefault}{\sfdefault}{m}{sl}
\SetMathAlphabet{\mathsfit}{bold}{\encodingdefault}{\sfdefault}{bx}{n}

\def\emD{{D}}

\newcommand{\R}{\mathbb{R}}

\newcommand{\concat}{\mathbin{.}}

%% file: 01.introduction.tex
\section{Introduction} \label{sec:introduction}

\begin{figure}[t]
    \centering
    \input{figures/j_speedup_bars}
    \caption{Speedup over autoregressive decoding of every method on every target model, mean of the speedups on the ten datasets. JIT with $\gamma = 6$. Pattern bars are used for methods that use a pre-trained draft model. Solid bars are used for methods that do not need a pre-trained draft model.}
    \label{fig:speedup-bars}
\end{figure}
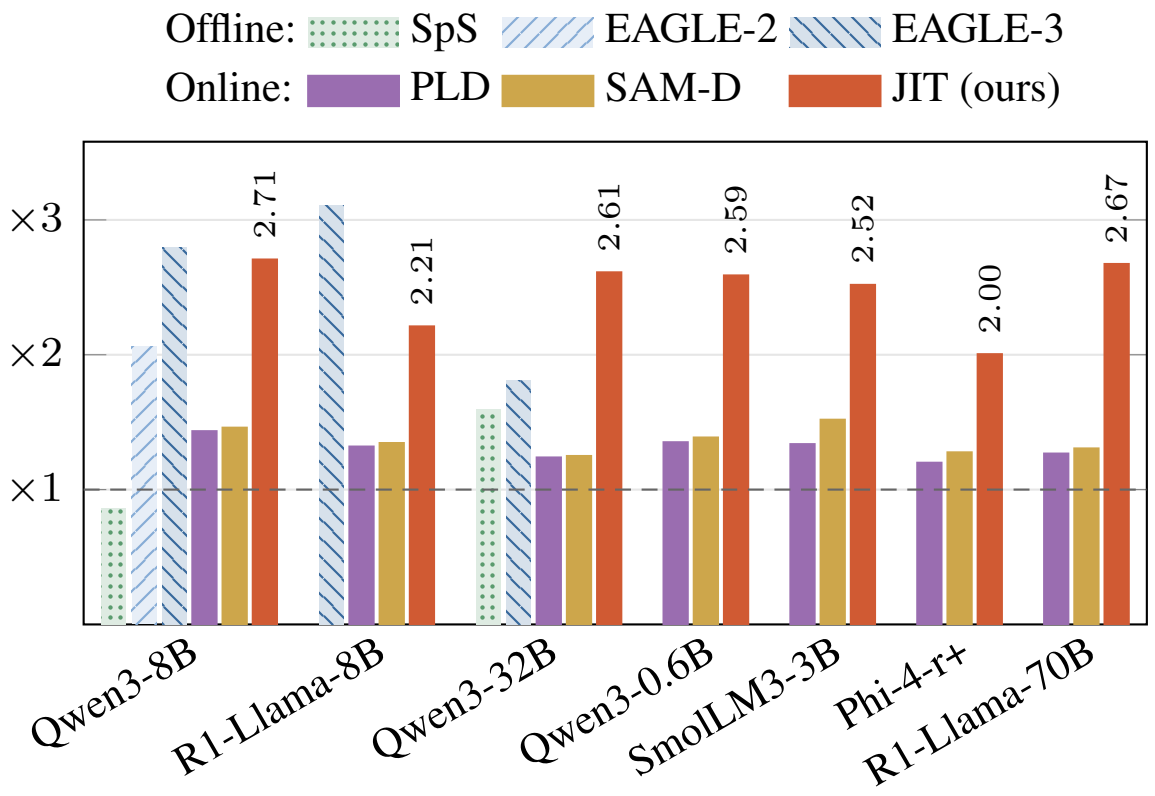

Speculative decoding \citep{leviathan2023speculativedecoding, chen2023acceleratinglargelanguagemodel, stern2018blockwiseparallel} is an \emph{exact} sampling algorithm that allows to accelerate generation from a (autoregressive) large language model.
To sample from the target model distribution, speculative decoding relies on a faster draft model from which a draft continuation is drawn.
The target model then evaluates the draft continuation in a single forward pass, accepting a prefix of this draft according to an acceptance rule and rejecting the rest of the draft.
This process is repeated until the end of the sequence is encountered.
Accepting several tokens with a single target model evaluation results in a generation speedup, despite the extra cost incurred by the draft model.

The main improvements to this initial scheme include:
\textbf{(i)} improving the draft quality,
\textbf{(ii)} increasing the number of draft continuations evaluated simultaneously,
\textbf{(iii)} improving the draft generation speed.
We measure the draft quality by the mean accepted length, the number of tokens produced in a single target model's forward pass.

State-of-the-art approaches pursue these directions with draft models trained on the target model.
Feature regression predicts the next hidden features of the target, which its output head turns into draft distributions \citep{li2024eagle, li2024eagle2, li2025eagle3, zhang2025hass}.
Multi-token prediction drafts several future tokens in a single forward, with additional heads on the target \citep{cai2024medusa} or with a parallel draft model \citep{xiao2024parallelspec, an2026pard, hui2026peagle}.
Tree verification evaluates several draft continuations in a single target forward \citep{miao2024specinfer, cai2024medusa, li2024eagle2}.
Online adaptation keeps training the draft model after its deployment, on the queries that users send to the system \citep{liu2024osd}.
Training-free approaches instead copy $n$-grams from the prompt or the generation \citep{saxena2023pld, fu2024lookahead, luo2025tokenrecycling, hu2025samdecoding}, or retrieve them from a corpus \citep{he2024rest}.

These approaches have limitations.
A trained draft model is specific to its target model: it must be trained again for every new target, at a significant compute cost, and is not available when a model is released.
It is trained offline on a fixed corpus, whose responses can differ from those it drafts at inference, in their domain and in their length.
Once trained, it is fixed: it cannot adapt to the response that it is drafting, for instance to the topic or the vocabulary of this response, and online adaptation only updates it between responses.
Training-free approaches avoid these costs, but their gains concentrate on text that repeats its context \citep{xia2024specbench}, and several of them are restricted to greedy decoding.
On small target models, the cost of drafting can even cancel the gains of draft models \citep{mainardi2026empirical}.

However, speculative decoding itself produces training data for a draft model.
To verify a draft, the target model computes its exact hidden states and next-token distributions at every drafted position, which can serve as supervision for the draft model.
A draft model can therefore learn during the generation, from the response being generated, at no extra cost for the target model.
We hypothesize that the continuation of a response is better predicted from the response itself than from other responses.
Such a draft model needs no offline training, applies to any target model, and improves as the response grows.
It must however be updated after every verification, at a small cost, and without changing the distribution of the generated text.

We propose to draft with a regressor fitted online on the last hidden-states (which we call features) of the target model.
The regressor predicts the features of the next position from the features and the token of the current position, and the output layer of the target model turns the predicted features into a distribution over the next token.
Feeding the predicted features and the drafted token back to the regressor drafts the following tokens.
The regressor is a kernel ridge regressor, whose solution has a closed form that can be updated exactly when training examples are added or removed.
After every verification, the features computed by the target model give new training examples: the regressor adds them and forgets the oldest ones, so that the cost of an update stays bounded.

Our contributions can be summarized as:
\begin{enumerate}
    \item we propose just-in-time (JIT) speculative decoding, where the draft model is learned during generation, without requiring any pre-trained draft model;
    \item we develop a JIT draft model based on a kernel regression model, for which online updates have efficient closed-form solutions;
    \item we evaluate our approach on seven target models from $0.6$B to $70$B parameters and ten datasets, including long reasoning tasks, showing that JIT speculative decoding outperforms other training-free methods and is competitive with trained draft models;%
\iftaclpubformat%
        \footnote{Our code is available at \url{https://github.com/ayoubhammal/jit-speculation}.}
\fi
    \item we show that our approach also speeds up small target models, the hardest setting for speculative decoding \citep{mainardi2026empirical};
    \item we conduct an ablation study of our approach which shows that our drafter benefits from the kernel non-linearity and generalizes better intra-response compared to inter-responses.
\end{enumerate}

\paragraph{Notations.}
We will use $[k]$ to refer to the set $\{1, \dots, k\}$ for $k > 0$.
We write the concatenation of two sequences, or of two vectors, as $\vx \concat \vy$.
We use $\triangle(k)$ to denote the simplex of dimension $k-1$.
For a sequence $\vx$ of size $n$, we denote by $\evx_i$ the $i$-th element of $\vx$, $\vx_{<i} = \langle \evx_1, \dots, \evx_{i-1} \rangle$ for $i > 0$ and we denote by $\epsilon$ the empty sequence or vector $\vx_{<1}$.

Scalars are denoted by lowercase letters (\emph{e.g.}, $x$, $y$).
Vectors are denoted by lowercase bold letters (\emph{e.g.}, $\vv$, $\vw$).
Matrices are denoted by uppercase bold letters (\emph{e.g.}, $\mA$, $\mB$).

%% file: figures/j_speedup_bars.tex
\begin{tikzpicture}
    \begin{axis}[
        scale only axis, width={\columnwidth-19pt}, height={0.62\columnwidth-45pt},
        xmin=-1.0, xmax=34.2, ymin=0, ymax=3.58,
        xtick={2.5, 8.7, 14.4, 19.6, 23.8, 28.0, 32.2}, xticklabels={Qwen3-8B, R1-Llama-8B, Qwen3-32B, Qwen3-0.6B, SmolLM3-3B, Phi-4-r+, R1-Llama-70B}, major x tick style={draw=none},
        xticklabel style={rotate=30, anchor=north east, font=\scriptsize, inner sep=1pt},
        ytick={1, 2, 3}, yticklabels={$\times 1$, $\times 2$, $\times 3$},
        tick label style={font=\scriptsize},
        legend columns=4, legend style={font=\scriptsize, draw=none, fill=none, at={(0.5,1.02)}, anchor=south},
        legend cell align=left,
        offline legend/.style={legend image code/.code={\fill[##1] (0cm,-0.1cm) rectangle (0.6cm,0.1cm);}},
        ymajorgrids, grid style={gray!20},
    ]
        \addlegendimage{empty legend}
        \addlegendentry{Offline:}
        \addlegendimage{offline legend, fill=methodsps!20, draw=none, postaction={pattern={Dots[distance=2pt, radius=0.4pt]}, pattern color=methodsps, draw=none}}
        \addlegendentry{SpS}
        \addlegendimage{offline legend, fill=methodeagletwo!20, draw=none, postaction={pattern={Lines[angle=45, distance=2.5pt, line width=0.4pt]}, pattern color=methodeagletwo, draw=none}}
        \addlegendentry{EAGLE-2}
        \addlegendimage{offline legend, fill=methodeaglethree!20, draw=none, postaction={pattern={Lines[angle=-45, distance=2.5pt, line width=0.4pt]}, pattern color=methodeaglethree, draw=none}}
        \addlegendentry{EAGLE-3}
        \addlegendimage{empty legend}
        \addlegendentry{Online:}
        \addlegendimage{area legend, fill=methodpld, draw=methodpld}
        \addlegendentry{PLD}
        \addlegendimage{area legend, fill=methodsamd, draw=methodsamd}
        \addlegendentry{SAM-D}
        \addlegendimage{area legend, fill=methodours, draw=methodours}
        \addlegendentry{JIT (ours)}
        \addplot[ybar, bar width=0.8, bar shift=0pt, fill=methodsps!20, draw=none, postaction={pattern={Dots[distance=2pt, radius=0.4pt]}, pattern color=methodsps, draw=none}, forget plot] coordinates {(0.0, 0.866)};
        \addplot[ybar, bar width=0.8, bar shift=0pt, fill=methodeagletwo!20, draw=none, postaction={pattern={Lines[angle=45, distance=2.5pt, line width=0.4pt]}, pattern color=methodeagletwo, draw=none}, forget plot] coordinates {(1.0, 2.061)};
        \addplot[ybar, bar width=0.8, bar shift=0pt, fill=methodeaglethree!20, draw=none, postaction={pattern={Lines[angle=-45, distance=2.5pt, line width=0.4pt]}, pattern color=methodeaglethree, draw=none}, forget plot] coordinates {(2.0, 2.796)};
        \addplot[ybar, bar width=0.8, bar shift=0pt, fill=methodpld, draw=methodpld, forget plot] coordinates {(3.0, 1.433)};
        \addplot[ybar, bar width=0.8, bar shift=0pt, fill=methodsamd, draw=methodsamd, forget plot] coordinates {(4.0, 1.459)};
        \addplot[ybar, bar width=0.8, bar shift=0pt, fill=methodours, draw=methodours, forget plot, nodes near coords, nodes near coords style={font=\tiny, rotate=90, anchor=west, /pgf/number format/.cd, fixed, precision=2, zerofill}] coordinates {(5.0, 2.706)};
        \addplot[ybar, bar width=0.8, bar shift=0pt, fill=methodeaglethree!20, draw=none, postaction={pattern={Lines[angle=-45, distance=2.5pt, line width=0.4pt]}, pattern color=methodeaglethree, draw=none}, forget plot] coordinates {(7.2, 3.109)};
        \addplot[ybar, bar width=0.8, bar shift=0pt, fill=methodpld, draw=methodpld, forget plot] coordinates {(8.2, 1.319)};
        \addplot[ybar, bar width=0.8, bar shift=0pt, fill=methodsamd, draw=methodsamd, forget plot] coordinates {(9.2, 1.345)};
        \addplot[ybar, bar width=0.8, bar shift=0pt, fill=methodours, draw=methodours, forget plot, nodes near coords, nodes near coords style={font=\tiny, rotate=90, anchor=west, /pgf/number format/.cd, fixed, precision=2, zerofill}] coordinates {(10.2, 2.210)};
        \addplot[ybar, bar width=0.8, bar shift=0pt, fill=methodsps!20, draw=none, postaction={pattern={Dots[distance=2pt, radius=0.4pt]}, pattern color=methodsps, draw=none}, forget plot] coordinates {(12.4, 1.595)};
        \addplot[ybar, bar width=0.8, bar shift=0pt, fill=methodeaglethree!20, draw=none, postaction={pattern={Lines[angle=-45, distance=2.5pt, line width=0.4pt]}, pattern color=methodeaglethree, draw=none}, forget plot] coordinates {(13.4, 1.811)};
        \addplot[ybar, bar width=0.8, bar shift=0pt, fill=methodpld, draw=methodpld, forget plot] coordinates {(14.4, 1.238)};
        \addplot[ybar, bar width=0.8, bar shift=0pt, fill=methodsamd, draw=methodsamd, forget plot] coordinates {(15.4, 1.249)};
        \addplot[ybar, bar width=0.8, bar shift=0pt, fill=methodours, draw=methodours, forget plot, nodes near coords, nodes near coords style={font=\tiny, rotate=90, anchor=west, /pgf/number format/.cd, fixed, precision=2, zerofill}] coordinates {(16.4, 2.611)};
        \addplot[ybar, bar width=0.8, bar shift=0pt, fill=methodpld, draw=methodpld, forget plot] coordinates {(18.6, 1.351)};
        \addplot[ybar, bar width=0.8, bar shift=0pt, fill=methodsamd, draw=methodsamd, forget plot] coordinates {(19.6, 1.386)};
        \addplot[ybar, bar width=0.8, bar shift=0pt, fill=methodours, draw=methodours, forget plot, nodes near coords, nodes near coords style={font=\tiny, rotate=90, anchor=west, /pgf/number format/.cd, fixed, precision=2, zerofill}] coordinates {(20.6, 2.588)};
        \addplot[ybar, bar width=0.8, bar shift=0pt, fill=methodpld, draw=methodpld, forget plot] coordinates {(22.8, 1.337)};
        \addplot[ybar, bar width=0.8, bar shift=0pt, fill=methodsamd, draw=methodsamd, forget plot] coordinates {(23.8, 1.518)};
        \addplot[ybar, bar width=0.8, bar shift=0pt, fill=methodours, draw=methodours, forget plot, nodes near coords, nodes near coords style={font=\tiny, rotate=90, anchor=west, /pgf/number format/.cd, fixed, precision=2, zerofill}] coordinates {(24.8, 2.518)};
        \addplot[ybar, bar width=0.8, bar shift=0pt, fill=methodpld, draw=methodpld, forget plot] coordinates {(27.0, 1.199)};
        \addplot[ybar, bar width=0.8, bar shift=0pt, fill=methodsamd, draw=methodsamd, forget plot] coordinates {(28.0, 1.276)};
        \addplot[ybar, bar width=0.8, bar shift=0pt, fill=methodours, draw=methodours, forget plot, nodes near coords, nodes near coords style={font=\tiny, rotate=90, anchor=west, /pgf/number format/.cd, fixed, precision=2, zerofill}] coordinates {(29.0, 2.004)};
        \addplot[ybar, bar width=0.8, bar shift=0pt, fill=methodpld, draw=methodpld, forget plot] coordinates {(31.2, 1.267)};
        \addplot[ybar, bar width=0.8, bar shift=0pt, fill=methodsamd, draw=methodsamd, forget plot] coordinates {(32.2, 1.305)};
        \addplot[ybar, bar width=0.8, bar shift=0pt, fill=methodours, draw=methodours, forget plot, nodes near coords, nodes near coords style={font=\tiny, rotate=90, anchor=west, /pgf/number format/.cd, fixed, precision=2, zerofill}] coordinates {(33.2, 2.673)};

        \draw[black!60, densely dashed] (axis cs:-1.0, 1) -- (axis cs:34.2, 1);
    \end{axis}
\end{tikzpicture}

%% file: 02.background.tex
\section{Background} \label{sec:background}

Given a vocabulary $V = [|V|]$, an autoregressive language model defines the probability of a sequence $\vy \in V^*$ given a prefix $\vx \in V^n$ for $n > 0$ as a product of conditional probabilities of its tokens:
\[
    p(\vy \mid \vx) = \prod_{i=1}^{|\vy|} p(\evy_i \mid \vx \concat \vy_{<i}).
\]
Through this causal dependency over a sequence, sequence generation from this model is tractable via ancestral sampling until the end-of-sequence token is generated:
\[
    \evy_1 \sim p(\cdot \mid \vx \concat \vy_{<1}), \evy_2 \sim p(\cdot \mid \vx \concat \vy_{<2}), \dots
\]
Unfortunately, because of this causal dependency, generation is sequential over sequence positions and is not trivially parallelizable, despite modern architectures allowing efficient parallel scoring over sequence positions \citep{vaswani2017attentionisallyouneed, gu2024mamba}.

Speculative decoding \citep{leviathan2023speculativedecoding} exploits this asymmetry between sequential sampling and parallel scoring.
A cheap \emph{draft model} $q$ proposes a candidate continuation, and a single forward pass of the expensive \emph{target model} $p$ then verifies the whole continuation at once, generating in the best-case scenario several tokens with a single evaluation of $p$.

\subsection{Speculative Decoding} \label{sec:background-speculative-decoding}

We are interested in sampling continuations of a prefix $\vx \in V^{n}$ from the distribution of the target model:
\[
    y \sim p (\cdot \mid \vx).
\]
In what follows, we will focus on a single speculative step from this prefix.

Speculative sampling \citep{leviathan2023speculativedecoding} produces a sample from $p (\cdot \mid \vx)$ in three steps:
\textbf{(1)} a candidate token $\widehat{y} \in V$ is sampled from the draft distribution $q (\cdot \mid \vx)$;
\textbf{(2)} the candidate token $\widehat{y}$ is returned (accepted) with probability $\min ( 1, p(\widehat{y} \mid \vx) / q(\widehat{y} \mid \vx) )$;
\textbf{(3)} otherwise, a token $y$ is sampled using \emph{adjusted probabilities} of the form
\[
    \frac{\max \left (0, p (y \mid \vx) - q (y \mid \vx) \right )}{\sum_{y' \in V} \max \left ( 0, p (y' \mid \vx) - q (y' \mid \vx) \right)}.
\]
The returned token follows the target distribution $p (\cdot \mid \vx)$ whatever the draft model is, which makes the procedure exact.

In practice, the draft model generates a draft $\widehat{\vy} \in V^\gamma$ of $\gamma$ tokens autoregressively, and the target model evaluates the $\gamma + 1$ conditional distributions $p (\cdot \mid \vx \concat \widehat{\vy}_{<i})$, for $i \in [\gamma + 1]$, in a single forward pass.
The draft tokens are tested in order with \textbf{(2)}, the longest accepted prefix is kept, and a \emph{bonus token} is sampled with \textbf{(3)} at the first rejected position, or from the target distribution after the draft when every draft token is accepted.
A step therefore produces between $1$ and $\gamma + 1$ tokens with a single forward pass of the target model, and we call the mean number of tokens produced per step the mean accepted length $\tau$.

\subsection{Dynamic Draft Trees} \label{sec:background-eagle2}

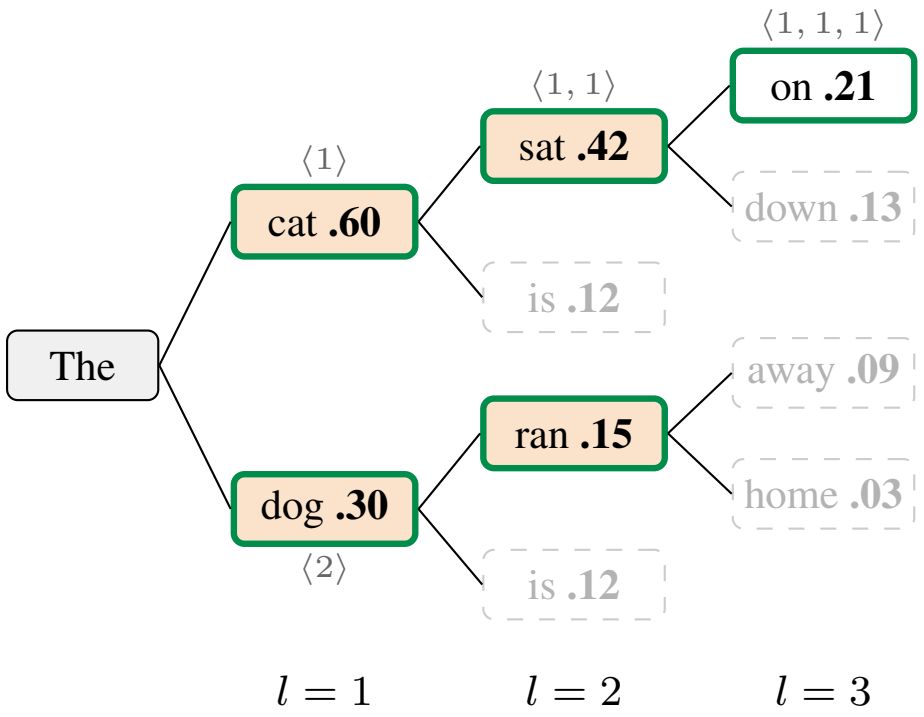
\begin{figure}[t]
    \centering
    \input{figures/a_draft_tree}
    \caption{Construction of a dynamic draft tree with $b = 2$, $\gamma = 3$ and $m = 5$, from the root token ``The''. Numbers are node values, and addresses such as $\langle 1, 1 \rangle$ are paths. Filled nodes are expanded, the $m = 5$ nodes with a thick border form the draft, and dashed nodes are dropped candidates.}
    \label{fig:a-draft-tree}
\end{figure}

EAGLE-2 \citep{li2024eagle2} extends the draft of Section~\ref{sec:background-speculative-decoding} to a draft tree \citep{miao2024specinfer} of depth $\gamma \geq 1$, rooted at the last token $\evx_n$, whose shape depends on the prefix.
The draft tree is built in two phases.
A candidate tree is first grown level by level from the root $\evx_n$ by a beam search of width $b$ and depth $\gamma$ scored by the draft model's probability for each branch: only the $b$ most valuable nodes of each level are expanded, and the other nodes stay in the candidate tree.
After that, the $m$ most valuable nodes of the candidate tree are selected to form the draft tree, also rooted at $\evx_n$, and the other nodes are discarded.
Since every factor of a value is at most $1$, a node is never more valuable than its parent, so with ties broken toward shallower nodes, the draft tree is connected.
Figure~\ref{fig:a-draft-tree} illustrates the two phases on an example.

We identify nodes by their Gorn addresses where an address $\va = \langle \eva_1, \dots, \eva_l \rangle$ denotes a path in the tree and selects the $\eva_1$-th child of the root, then the $\eva_2$-th child of this node, and so on.
We denote the addresses of the children of $\va$ as $\va \concat 1, \va \concat 2, \dots$.
We denote by $\widehat{y}(\va)$ the draft token of the node $\va$, and by $\widehat{\vy}(\va) = \langle \widehat{y}(\va_{<2}), \dots, \widehat{y}(\va) \rangle$ the draft tokens along the path $\va$, excluding the root as the root is already part of the prefix.
Figure~\ref{fig:a-draft-tree} shows the example of two selected paths ending at nodes $\langle 1, 1, 1 \rangle$ and $\langle 2, 1 \rangle$.

\paragraph{Multi-round verification.}
Multi-round verification is an adaptation of the algorithm presented in Section~\ref{sec:background-speculative-decoding} to a draft tree.
A single forward pass of the target model, with a tree attention mask \citep{miao2024specinfer, cai2024medusa} in which each draft token attends to the prefix $\vx$ and to its ancestors, computes the target distribution of every node.
The tree is then verified from the root with the multi-round speculative sampling of SpecInfer \citep{miao2024specinfer}.
At a node $\va$, the current target distribution starts as $p^{(1)}(\cdot \mid \vx \concat \widehat{\vy}(\va))$, and the children of $\va$ in the draft tree are tested by decreasing draft probability.
Since the children are a deterministic function of the prefix, each child $\widehat{y}(\va \concat i)$ is proposed with the point mass $\boldsymbol{\delta}_{\widehat{y}(\va \concat i)}$: step \textbf{(2)} accepts it with probability $p^{(i)}(\widehat{y}(\va \concat i) \mid \vx \concat \widehat{\vy}(\va))$, and after a rejection, step \textbf{(3)} sets the entry of $\widehat{y}(\va \concat i)$ in the current target distribution to zero and normalizes it, which gives $p^{(i+1)}(\cdot \mid \vx \concat \widehat{\vy}(\va))$.
An accepted child is appended to the prefix, and the verification continues at its children.
When every child is rejected, or when $\va$ has no children in the draft tree, the bonus token is sampled from the current target distribution.
The procedure remains exact, and EAGLE-3 \citep{li2025eagle3} keeps this draft tree and its verification.

A draft tree constructed with $b = 1$ is a draft chain, so draft trees generalize the draft of Section~\ref{sec:background-speculative-decoding}, and we use them in the rest of the paper.

%% file: figures/a_draft_tree.tex
\begin{tikzpicture}[
    nd/.style={draw=gray!70, rounded corners=2pt, minimum width=1.2cm, minimum height=0.46cm, inner sep=1pt, font=\scriptsize, fill=white},
    ex/.style={fill=figdraft!22},
    kept/.style={draw=figaccepted, very thick},
    dropped/.style={text=gray!60, draw=gray!40, dashed},
    rt/.style={draw, fill=gray!12, rounded corners=2pt, minimum width=1.0cm, minimum height=0.46cm, font=\scriptsize},
    ad/.style={font=\tiny, text=gray!80!black, inner sep=1pt},
    lv/.style={font=\scriptsize},
]
    \node[rt] (r) at (0, 0) {The};

    \node[nd, ex, kept] (a) at (1.6, 0.95) {cat \textbf{.60}};
    \node[nd, ex, kept] (b) at (1.6, -0.95) {dog \textbf{.30}};

    \node[nd, ex, kept] (c) at (3.25, 1.45) {sat \textbf{.42}};
    \node[nd, dropped] (d) at (3.25, 0.45) {is \textbf{.12}};
    \node[nd, ex, kept] (e) at (3.25, -0.45) {ran \textbf{.15}};
    \node[nd, dropped] (f) at (3.25, -1.45) {is \textbf{.12}};

    \node[nd, kept] (g) at (4.9, 1.85) {on \textbf{.21}};
    \node[nd, dropped] (h) at (4.9, 1.05) {down \textbf{.13}};
    \node[nd, dropped] (i) at (4.9, -0.05) {away \textbf{.09}};
    \node[nd, dropped] (k) at (4.9, -0.85) {home \textbf{.03}};

    \foreach \p/\c in {r/a, r/b, a/c, a/d, b/e, b/f, c/g, c/h, e/i, e/k} {
        \draw (\p.east) -- (\c.west);
    }

    \node[ad, above=0pt of a] {$\langle 1 \rangle$};
    \node[ad, below=0pt of b] {$\langle 2 \rangle$};
    \node[ad, above=0pt of c] {$\langle 1, 1 \rangle$};
    \node[ad, above=0pt of g] {$\langle 1, 1, 1 \rangle$};

    \node[lv] at (1.6, -2.15) {$l = 1$};
    \node[lv] at (3.25, -2.15) {$l = 2$};
    \node[lv] at (4.9, -2.15) {$l = 3$};
\end{tikzpicture}

%% file: 03.method.tex
\section{Drafting Model} \label{sec:method}

We assume that the target model can be written as:
\[
    p (y \mid \vx) \propto \exp f_\text{head}(\vf_\text{dec.}(\vx), y),
\]
where $\vf_\text{dec.} : V^{*} \to \R^{h}$ is the contextual feature extraction function of a transformer decoder \citep{vaswani2017attentionisallyouneed} with hidden state (or \emph{feature}) size $h > 0$, that is $\vf_\text{dec.}(\vx)$ is the hidden representation at the last layer for the last token of input $\vx$,
and $f_\text{head} : \R^{h} \times V \to \R$ is the scoring head of the decoder.
Moreover, we write $\vf_\text{emb} : V \to \R^{h}$ the embedding table function of the model.

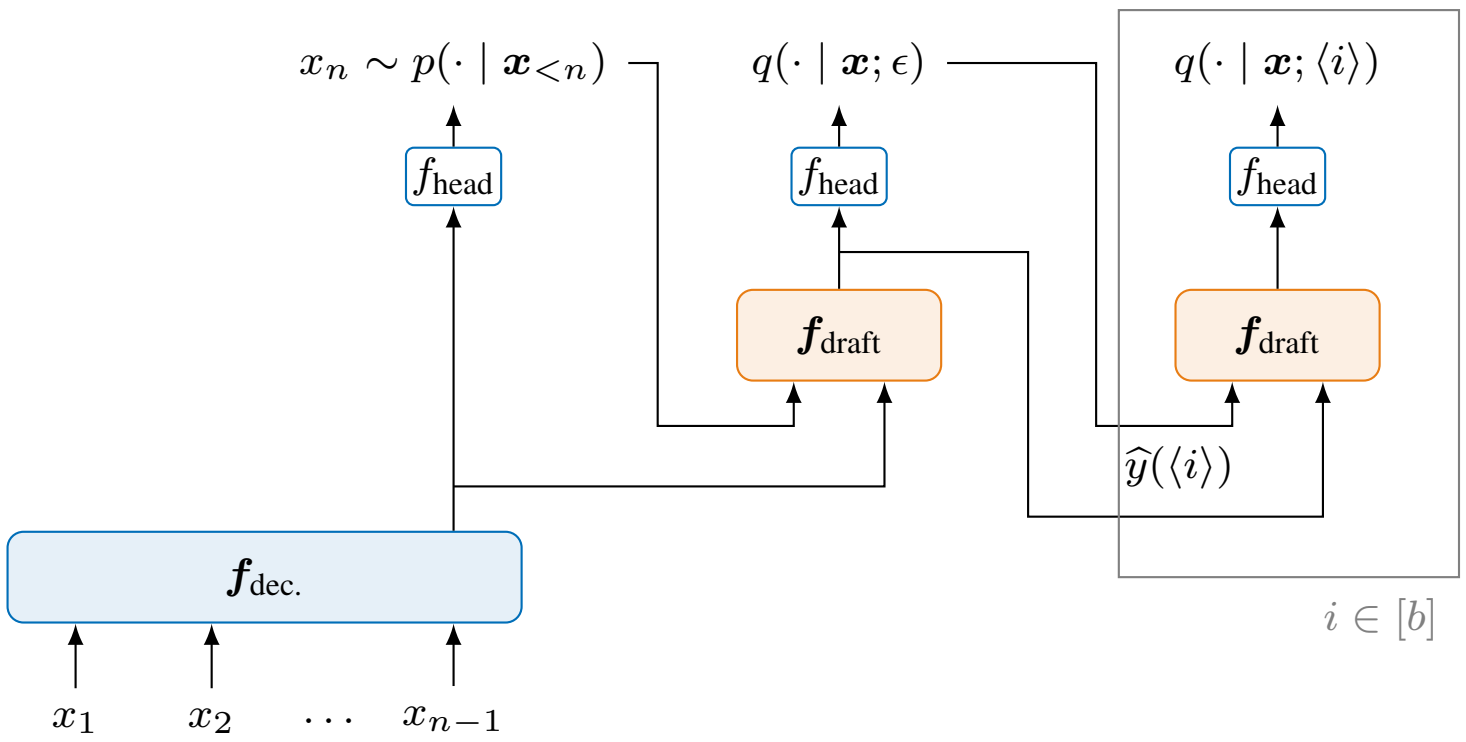
\begin{figure*}[t]
    \centering
    \input{figures/f_target_model}
    \caption{Form of the target model. The decoder $\vf_\text{dec.}$ maps the embeddings of the tokens of $\vx_{<n}$ to the features of its last position, from which the scoring head $f_\text{head}$ gives the next-token distribution $p(\cdot \mid \vx_{<n})$. Our regressor $\vf_\text{draft}$ predicts the features of the root of the draft tree from these features and the token $\evx_n$, which $f_\text{head}$ turns into its draft distribution.}
    \label{fig:target-model}
\end{figure*}

Similarly to EAGLE \citep{li2024eagle}, our draft model predicts future features instead of future tokens.
Given a prefix $\vx \in V^n$ whose last token $\evx_n$ was produced from the features $\vf_\text{dec.} (\vx_{< n})$,
the draft model approximate $\vf_\text{dec.} (\vx)$ relying on $\vf_\text{dec.} (\vx_{< n})$ and the sampled token $\evx_n$.
The next section introduces our draft model's form and distribution.

\subsection{Draft Tree Generation} \label{sec:method-drafting}

Let $\vf_\text{draft} : \R^{h} \times V \to \R^{h}$ be the draft model that predicts the next features from the previous ones and the last sampled token.\footnote{The token is required because the features of a position carry a distribution over the next token, and not the token that was sampled \citep{li2024eagle}.}
We define $\widetilde{\vh}(\vx, \va)$ as the predicted features for the node at address $\va$ in the draft tree of context $\vx \in V^n$, which is used to compute the draft distribution for node $\va$ as follows:
\[
    q(y \mid \vx; \va) \propto \exp f_\text{head}(\widetilde{\vh}(\vx, \va), y).
\]
The features can be recursively computed as follows:
\begin{align*}
    \widetilde{\vh}(\vx, \epsilon) &\triangleq \vf_\text{draft} \big( \vf_\text{dec.}(\vx_{<n}), \evx_n \big),
    \\
    \widetilde{\vh}(\vx, \va \concat i) &\triangleq \vf_\text{draft} \big( \widetilde{\vh}(\vx, \va), \widehat{y}(\va \concat i) \big).
\end{align*}
That is, the base case starts by predicting the features of the root node $\epsilon$ and the features of the other nodes are predicted then recursively.
Figure~\ref{fig:target-model} shows this recursion on the first level.

After verification of the draft tree, the target model produces the \emph{true features} or \emph{target features} for each token in the draft tree including for the root, which we write $\vh(\vx, \va) = \vf_\text{dec.}(\vx \concat \widehat{\vy}(\va))$.

\subsection{Regression Model} \label{sec:method-regressor}

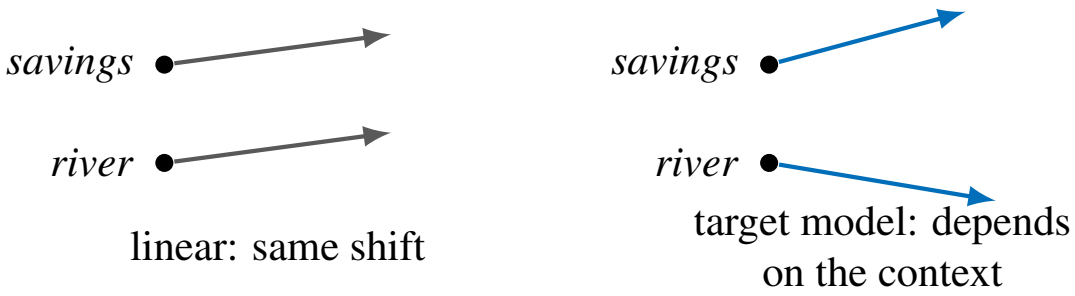
\begin{figure}[t]
    \centering
    \input{figures/e_kernel}
    \caption{Effect of the token \emph{bank} on the features of two contexts. For a given token, a linear regressor shifts the features of every context by the same vector, whereas the shift of the target model depends on the context.}
    \label{fig:e-kernel}
\end{figure}

We now define our regression model used to recursively predict future features.
Let $z(\vh, y)$ be the concatenation of feature $\vh \in \R^h$ and embedding of token $y \in V$:
\[
    z(\vh, y) = \begin{bmatrix} \vh, \\ \beta \vf_\text{emb}(y) \end{bmatrix} \in \R^{2 h},
\]
where $\beta > 0$ scales the relative magnitude of each input.
Given a feature map $\phi$, our regression model is simply defined as:
\begin{align}
    \vf_\text{draft}(\vh, y) = \mW^\top \phi \big( z(\vh, y) \big),
    \label{eq:regressor}
\end{align}
where $\mW$ are the parameters of the draft model.
If $\phi$ is the identity map, we recover a simple linear regression model.
In such a model, linear interactions among the inputs do not allow the effect of the token to depend on the input features (the context).
However, the target model computes the hidden state of a position with nonlinear layers applied jointly to its token and to its context, so the same token leads to different features in different contexts, as the token ``bank'' after ``river'' and after ``savings'' as shown in Figure~\ref{fig:e-kernel}.
Therefore, we focus on non-linear feature maps.

To learn parameters of the model, we assume access to a set of input $\mZ_j$ and gold output $\mT_j$ pairs, $j \in [s]$.
The training objective for our regression model is defined as a regularized least-squares regression problem:
\begin{multline}
    \min_{\mW} \sum_{j = 1}^{s} \| \mT_j - \mW^\top \phi(\mZ_j) \|^2_2 + \lambda \| \mW \|_\mathrm{F}^2,
    \label{eq:ridge}
\end{multline}
where $\| \cdot \|_\mathrm{F}$ is the Frobenius norm and $\lambda > 0$ a regularization hyperparameter.

Instead of solving the objective in Eq.\ (\ref{eq:ridge}) for the primal variable $\mW$,
we can solve the dual problem \citep{vandenberghe2004convex} and express the prediction function in Eq.\ (\ref{eq:regressor}) as a linear combination of ``prototypes'' \citep{scholkopf2001representer}:
\begin{align} \label{eq:solution}
        &\vf_\text{draft}(\vh, y) = \sum_{j=1}^s \mC_j \kappa(\mZ_j, z(\vh, y)),
        \\
\intertext{where $\kappa(\vz, \vz') = \phi(\vz)^\top\phi(\vz')$ is the kernel function, which can be interpreted as a similarity function. The optimal dual variables (or prototypes) $\mC$ are defined as \citep{saunders1998ridge}:}
    \label{eq:offlineC}
        &\mC = \mP \mT \in \R^{s \times h},
        \\
    \label{eq:offlineP}
        &\mP = (\mD + \lambda \mI)^{-1} \in \R^{s \times s},
\end{align}
where $\mD \in \R^{s \times s}$ is the training data kernel matrix, with $\emD_{j j'} \triangleq \kappa(\mZ_j, \mZ_{j'})$.
In practice, $\mP$ can be computed with Cholesky factorization, since $\mD + \lambda \mI$ is positive definite \citep{golub2013matrix}.

\paragraph{Kernel.}
The dual solution depends only on the choice of the kernel $\kappa$, which can be computed in closed form without computing $\phi$ in many cases \citep{scholkopf2002learning}.
In practice, we use the sum of a linear and a Gaussian kernel:
\[
    \kappa(\vz, \vz') = \vz^\top \vz' + \alpha \exp \left ( - \frac{\| \vz - \vz' \|_2^2}{2 \sigma^2} \right ),
\]
where $\alpha > 0$ is the amplitude and $\sigma > 0$ the bandwidth.

%% file: figures/f_target_model.tex
\begin{tikzpicture}[
    tok/.style={font=\scriptsize, minimum height=0.4cm},
    lb/.style={font=\scriptsize},
    tg/.style={draw=figtarget, fill=figtarget!10, rounded corners=3pt, font=\scriptsize, align=center},
    rg/.style={draw=figdraft, fill=figdraft!12, rounded corners=3pt, font=\scriptsize, align=center, minimum height=0.6cm},
    emb/.style={draw=figtarget, fill=white, rounded corners=1.5pt, font=\scriptsize, minimum width=0.6cm, minimum height=0.38cm, inner sep=1pt},
]
    \node[tok] (x1) at (0, 0) {$\evx_1$};
    \node[tok] (x2) at (0.9, 0) {$\evx_2$};
    \node[tok] at (1.7, 0) {$\dots$};
    \node[tok] (xn) at (2.5, 0) {$\evx_{n-1}$};

    \node[tg, minimum width=3.4cm, minimum height=0.6cm] (dec) at (1.25, 0.95) {$\vf_\text{dec.}$};
    \foreach \t in {x1, x2, xn} { \draw[->] (\t.north) -- (\t.north |- dec.south); }
    \node[emb] (hd1) at (2.5, 3.6) {$f_\text{head}$};
    \draw[->] (xn |- dec.north) -- (hd1);
    \node[lb] (p) at (2.5, 4.35) {$\evx_n \sim p(\cdot \mid \vx_{<n})$};
    \draw[->] (hd1) -- (p);

    \node[rg, minimum width=1.35cm] (dr) at (5.05, 2.55) {$\vf_\text{draft}$};
    \draw[->] (2.5, 1.55) -| ([xshift=0.3cm]dr.south);
    \draw[->] (p.east) -| (3.85, 1.95) -| ([xshift=-0.3cm]dr.south);
    \node[emb] (hd2) at (5.05, 3.6) {$f_\text{head}$};
    \draw[->] (dr) -- (hd2);
    \node[lb] (q) at (5.05, 4.35) {$q(\cdot \mid \vx ; \epsilon)$};
    \draw[->] (hd2) -- (q);

    \node[rg, minimum width=1.35cm] (dr3) at (7.95, 2.55) {$\vf_\text{draft}$};
    \draw[->] (5.05, 3.1) -| (6.3, 1.35) -| ([xshift=0.3cm]dr3.south);
    \draw[->] (q.east) -| (6.75, 1.95) -| ([xshift=-0.3cm]dr3.south);
    \node[lb, anchor=north] at (7.3, 1.95) {$\widehat{y}(\langle i \rangle)$};
    \node[emb] (hd3) at (7.95, 3.6) {$f_\text{head}$};
    \draw[->] (dr3) -- (hd3);
    \node[lb] (qi) at (7.95, 4.35) {$q(\cdot \mid \vx ; \langle i \rangle)$};
    \draw[->] (hd3) -- (qi);
    \draw[gray] (6.9, 0.95) rectangle (9.15, 4.7);
    \node[lb, anchor=north east, text=gray] at (9.15, 0.95) {$i \in [b]$};
\end{tikzpicture}

%% file: figures/e_kernel.tex
\begin{tikzpicture}[pt/.style={circle, fill=black, inner sep=1.2pt}, lb/.style={font=\scriptsize}]
    \node[pt, label={[lb]left:\emph{river}}] (r) at (0.6, -0.9) {};
    \node[pt, label={[lb]left:\emph{savings}}] (s) at (0.6, -0.25) {};
    \draw[->, thick, gray!70!black] (r) -- ++(1.5, 0.2);
    \draw[->, thick, gray!70!black] (s) -- ++(1.5, 0.2);
    \node[lb, align=center] at (1.35, -1.45) {linear: same shift};
    \node[pt, label={[lb]left:\emph{river}}] (r2) at (4.6, -0.9) {};
    \node[pt, label={[lb]left:\emph{savings}}] (s2) at (4.6, -0.25) {};
    \draw[->, thick, figtarget] (r2) -- ++(1.5, -0.25);
    \draw[->, thick, figtarget] (s2) -- ++(1.3, 0.35);
    \node[lb, align=center] at (5.35, -1.45) {target model: depends\\on the context};
\end{tikzpicture}

%% file: 04.optimization.tex
\section{Online Optimization} \label{sec:optimization}

We call our method just-in-time (JIT) speculative decoding as its draft model is fitted on-the-fly during generation, on the prompt and then on the response as it is generated, instead of ahead of time on a fixed corpus.\footnote{JIT only changes the draft model: it can be adapted to any draft tree generation method and any verification algorithm.}
In other words, at each speculative generation step, we need to refit the matrices $\mC$ and $\mP$ as defined in Equations~(\ref{eq:offlineC})--(\ref{eq:offlineP}) on the pairs of the last verification.
At the beginning of the generation, the draft model is fitted only on features from the prompt, then updated after every verification.

\subsection{Online Training Data} \label{sec:method-pairs}

The prompt and the verified trees provide training pairs.
A pair maps the features of a position and the token that follows to the features of that token:
\[
    \left ( z \left (\vh_\text{parent}, \text{token} \right ), \vh_\text{token} \right ) \in \R^{2h} \times \R^{h}.
\]
We distinguish two kinds of pairs.

\paragraph{Accepted pairs.}
\emph{Accepted pairs} lie on the current generation prefix.
For the current prefix $\vx$, each position $j \geq 2$ whose features are known gives the pair
\[
    \left ( z \left ( \vf_\text{dec.}(\vx_{<j}), \evx_j \right ), \vf_\text{dec.}(\vx_{< j + 1}) \right ).
\]
A prompt of $n$ tokens thus gives $n - 1$ accepted pairs.

\begin{figure}[t]
    \centering
    \input{figures/d_pairs}
    \caption{Training pairs after a verification of $m = 5$ draft nodes, of which $k = 2$ (a and d) are accepted. Each edge, from a parent to a token, gives the pair $(z (\vh_\text{parent}, \text{token}), \vh_\text{token})$: the edges of the sequence give accepted pairs, and the edges outside the accepted path give rejected pairs.}
    \label{fig:d-pairs}
\end{figure}
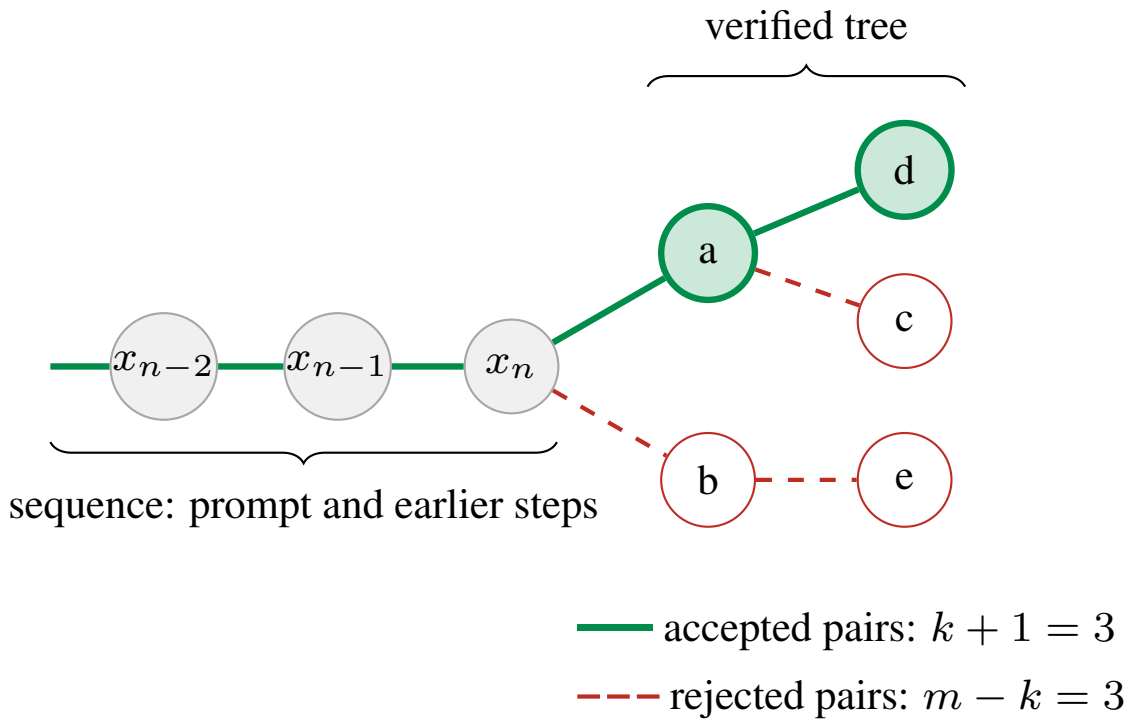

\paragraph{Rejected pairs.}
Every edge of a verified tree also gives a pair.
A verification computes the target features of the root and of the $m$ nodes of the tree, and these features are exact.
An edge is therefore a true transition of the target model, which gives, for a node $\va$ at depth $l = |\va| \geq 1$, the pair
\[
    \Big( z \big ( \vh(\vx, \va_{< l}), \widehat{y}(\va) \big ), \vh(\vx, \va) \Big).
\]
The root gives the accepted pair of position $n$, and each accepted node gives the pair of its token.
A verification that accepts $k$ draft tokens therefore gives $m + 1$ pairs: $k + 1$ accepted pairs, and $m - k$ rejected pairs for the nodes outside the accepted path (Figure~\ref{fig:d-pairs}).
These nodes are not part of the sequence, but their target features are exact.

\subsection{Solution and Updates} \label{sec:optimization-updates}

After each verification, the regressor adds the $k_\text{new} = m + 1$ new pairs and forgets $r$ of its pairs, the oldest ones beyond its budget (Section~\ref{sec:optimization-budget}).
Refitting $\mP$ and $\mC$ with Equations~(\ref{eq:offlineC})--(\ref{eq:offlineP}) would factorize a new kernel matrix at every step, so we update the matrices of the previous step instead, following kernel recursive least squares \citep{engel2004krls} for the added pairs and its sliding-window variant \citep{vanvaerenbergh2006slidingwindow} for the forgotten ones.

Let $\mZ \in \R^{s \times 2h}$ and $\mT \in \R^{s \times h}$ stack the inputs and outputs of the current pairs, and $\mZ_\text{new} \in \R^{k_\text{new} \times 2h}$ and $\mT_\text{new} \in \R^{k_\text{new} \times h}$ those of the new pairs.
The kernel matrices $\mD_\times \in \R^{s \times k_\text{new}}$ between the current and the new inputs, and $\mD_\text{new} \in \R^{k_\text{new} \times k_\text{new}}$ among the new inputs, are
\begin{equation} \label{eq:update-kernels}
    \begin{aligned}
        \emD_{\times, j i} &= \kappa(\mZ_j, \mZ_{\text{new},i}) \quad \text{for } j \in [s], i \in [k_\text{new}],\\
        \emD_{\text{new}, i i'} &= \kappa(\mZ_{\text{new},i}, \mZ_{\text{new},i'}) \quad \text{for } i, i' \in [k_\text{new}].
    \end{aligned}
\end{equation}

\paragraph{Adding pairs.}
The new pairs extend the regularized kernel matrix $\mD + \lambda \mI$ by a block row and a block column, which gives
\begin{equation} \label{eq:extended-kernel}
    \begin{bmatrix}
        \mD + \lambda \mI & \mD_\times
        \\
        \mD_\times^\top & \mD_\text{new} + \lambda \mI
    \end{bmatrix},
\end{equation}
whose inverse $\mP'$ is the matrix $\mP$ of the current and the new pairs.
Eliminating the first block from the second block row, as in Gaussian elimination, leaves in place of the second diagonal block the Schur complement $\mM \in \R^{k_\text{new} \times k_\text{new}}$ of $\mD + \lambda \mI$ \citep{golub2013matrix}, and since $\mP$ already inverts the first block, $\mM$ is the only matrix left to invert.
It is positive definite, like the extended matrix.
With the prediction errors $\mE \in \R^{k_\text{new} \times h}$ of the current regressor on the new pairs and the matrix $\mU \in \R^{(s + k_\text{new}) \times k_\text{new}}$, defined with $\mM$ as
\begin{equation} \label{eq:update-terms}
    \begin{aligned}
        \mM &= \mD_\text{new} + \lambda \mI - \mD_\times^\top \mP \mD_\times, \\
        \mE &= \mT_\text{new} - \mD_\times^\top \mC,
        \qquad
        \mU =
        \begin{bmatrix}
            \mP \mD_\times
            \\
            - \mI
        \end{bmatrix},
    \end{aligned}
\end{equation}
the solution on the current and the new pairs is
\begin{equation} \label{eq:update-add}
    \mP' = \bar{\mP} + \mU \mM^{-1} \mU^\top,
    \qquad
    \mC' = \bar{\mC} - \mU \mM^{-1} \mE,
\end{equation}
where $\bar{\mP}$ and $\bar{\mC}$ are $\mP$ and $\mC$ padded with zeros for the new pairs.
Each matrix thus changes by a correction of rank $k_\text{new}$.

\paragraph{Forgetting pairs.}
Forgetting $r$ pairs replaces $\mP'$ by the inverse of the regularized kernel matrix of the kept pairs, and $\mC'$ by their coefficients.
We write $\mA_\mathrm{r}$ for the rows of a matrix $\mA$ at the forgotten pairs.
With the kept pairs $\mathrm{k}$ before the forgotten pairs $\mathrm{r}$, the columns $\mG$ of $\mP'$ at the forgotten pairs and their square block $\mG_\mathrm{r}$ are
\[
    \mP' =
    \begin{bmatrix}
        \mP'_{\mathrm{k}\mathrm{k}} & \mP'_{\mathrm{k}\mathrm{r}}
        \\
        \mP'_{\mathrm{r}\mathrm{k}} & \mP'_{\mathrm{r}\mathrm{r}}
    \end{bmatrix},
    \quad
    \mG =
    \begin{bmatrix}
        \mP'_{\mathrm{k}\mathrm{r}}
        \\
        \mP'_{\mathrm{r}\mathrm{r}}
    \end{bmatrix},
    \quad
    \mG_\mathrm{r} = \mP'_{\mathrm{r}\mathrm{r}}.
\]
On the kept pairs, the new $\mP$ is a Schur complement, now of $\mG_\mathrm{r}$ in $\mP'$, and eliminating the rows and columns of $\mP'$ at the forgotten pairs gives
\begin{equation} \label{eq:update-forget}
    \mP \leftarrow \mP' - \mG \mG_\mathrm{r}^{-1} \mG^\top,
    \qquad
    \mC \leftarrow \mC' - \mG \mG_\mathrm{r}^{-1} \mH,
\end{equation}
where $\mH = \mC'_\mathrm{r}$ holds the rows of $\mC'$ at the forgotten pairs.
In these matrices, the kept rows and columns are the solution on the kept pairs, and those of the forgotten pairs are zero (Appendix~\ref{app:updates}).
The matrices $\mG$ and $\mH$ follow from the terms of the addition in Equation~(\ref{eq:update-add}), without forming $\mP'$ and $\mC'$,
\begin{equation} \label{eq:update-gh}
    \begin{aligned}
        \mG &= \bar{\mP}_\mathrm{r}^\top + \mU \mM^{-1} \mU_\mathrm{r}^\top, \\
        \mH &= \bar{\mC}_\mathrm{r} - \mU_\mathrm{r} \mM^{-1} \mE.
    \end{aligned}
\end{equation}
Replacing $\mP'$ and $\mC'$ by their expressions gives the whole update in a single step,
\begin{align}
    \mP &\leftarrow \bar{\mP} + \mU \mM^{-1} \mU^\top - \mG \mG_\mathrm{r}^{-1} \mG^\top, \label{eq:update-P} \\
    \mC &\leftarrow \bar{\mC} - \mU \mM^{-1} \mE - \mG \mG_\mathrm{r}^{-1} \mH, \label{eq:update-C}
\end{align}
after which the rows and columns of the forgotten pairs are zero and are deleted, and the new inputs are appended to $\mZ$.\footnote{The regressor is computed in float64, since in float32 the rounding errors of the updates make $\mM$ lose its positive definiteness after one to two thousand pairs, as the eigenvalues of the kernel matrix decay quickly and make its inversion numerically unstable \citep{engel2004krls}.}
This correction has rank $k_\text{new} + r$ (Figure~\ref{fig:g-update}) and reads and writes $\mP$ and $\mC$ once per step, and Appendix~\ref{app:updates} shows that it gives the exact solution on the kept and the new pairs.
The regressor is only updated between two steps, so the draft distributions of a step are fixed before its verification, and speculative decoding remains exact.

\subsection{Budget} \label{sec:optimization-budget}

The regressor holds at most $\omega$ pairs \citep{dekel2008forgetron, vanvaerenbergh2010fixedbudget}, which bounds its memory and its cost per step.
Once it is full, every step must forget as many pairs as it adds, and the choice of the forgotten pairs matters.
The two kinds of pairs play different roles, and each has its own first-in first-out queue \citep{vanvaerenbergh2006slidingwindow}.
Accepted pairs arrive at about one per generated token, and their value is long-range: they represent the response context.
Rejected pairs arrive at $m - k$ per step, most of the new pairs, and their value is mostly local: they are alternatives around the current position.
With $s_\text{accepted}$ and $s_\text{rejected}$ the numbers of pairs of each queue, the quotas are
\[
    s_\text{accepted} \leq \frac{\omega}{2},
    \qquad
    s_\text{rejected} \leq \omega - s_\text{accepted}.
\]
The accepted queue is thus a window over the last $\omega / 2$ positions of the sequence, and the rejected pairs use all the remaining room.
A prompt with more pairs than the accepted pairs quota only gives its last $\omega / 2$ pairs to the fit.
After each verification, the regressor adds the $k_\text{new}$ new pairs and forgets the oldest pairs beyond the quotas, in the single update of Section~\ref{sec:optimization-updates}.
It holds at most $\omega + k_\text{new}$ pairs during a step and $\omega$ pairs between steps, so that its memory and its costs no longer grow with the response.

%% file: figures/d_pairs.tex
\begin{tikzpicture}[
    sq/.style={draw=gray!70, fill=gray!12, circle, minimum size=0.62cm, inner sep=0pt, font=\scriptsize},
    ac/.style={draw=figaccepted, fill=figaccepted!20, very thick, circle, minimum size=0.62cm, inner sep=0pt, font=\scriptsize},
    rj/.style={draw=figrejected, fill=white, circle, minimum size=0.62cm, inner sep=0pt, font=\scriptsize},
    ae/.style={figaccepted, very thick},
    re/.style={figrejected, thick, dashed},
    lb/.style={font=\scriptsize, align=center},
]
    \node[sq] (s1) at (0, 0) {$\evx_{n-2}$};
    \node[sq] (s2) at (1.15, 0) {$\evx_{n-1}$};
    \node[sq] (r) at (2.3, 0) {$\evx_n$};
    \node[ac] (a) at (3.6, 0.75) {a};
    \node[rj] (b) at (3.6, -0.75) {b};
    \node[ac] (d) at (4.9, 1.3) {d};
    \node[rj] (c) at (4.9, 0.3) {c};
    \node[rj] (e) at (4.9, -0.75) {e};

    \draw[ae] (-0.75, 0) -- (s1);
    \draw[ae] (s1) -- (s2);
    \draw[ae] (s2) -- (r);
    \draw[ae] (r) -- (a);
    \draw[ae] (a) -- (d);
    \draw[re] (r) -- (b);
    \draw[re] (a) -- (c);
    \draw[re] (b) -- (e);

    \draw[decorate, decoration={brace, amplitude=4pt, mirror}] (-0.75, -0.5) -- (2.6, -0.5)
        node[lb, midway, below=5pt] {sequence: prompt and earlier steps};
    \draw[decorate, decoration={brace, amplitude=4pt}] (3.2, 1.85) -- (5.3, 1.85)
        node[lb, midway, above=5pt] {verified tree};

    \node[lb, anchor=west] at (2.6, -1.75) {\textcolor{figaccepted}{\rule[2pt]{0.5cm}{1.2pt}} accepted pairs: $k + 1 = 3$};
    \node[lb, anchor=west] at (2.6, -2.2) {\textcolor{figrejected}{\rule[2pt]{0.15cm}{0.8pt}\,\rule[2pt]{0.15cm}{0.8pt}\,\rule[2pt]{0.15cm}{0.8pt}} rejected pairs: $m - k = 3$};
\end{tikzpicture}

%% file: 05.related_work.tex
\section{Related Work} \label{sec:related_work}

\paragraph{Trained drafters.}
The draft model can be a smaller language model \citep{leviathan2023speculativedecoding}, additional heads on the target model \citep{cai2024medusa}, a feature-level model that predicts the features of the target model \citep{li2024eagle, li2024eagle2, li2025eagle3, zhang2025hass}, or a model that drafts several tokens in parallel \citep{xiao2024parallelspec, an2026pard, hui2026peagle}.
These drafters are trained offline, for a target model or a family of models, on a fixed corpus, and stay fixed during the generation.
Our drafter shares the feature-level design of EAGLE, but it has no trained parameters: it is fitted on the sequence being generated, and therefore applies to any target model that has the form of Section~\ref{sec:method} (an embedding table $\vf_\text{emb}$, a feature function $\vf_\text{dec.}$ and a scoring head $f_\text{head}$), including models that have no released drafter.

\paragraph{Adaptive drafters.}
Online speculative decoding \citep{liu2024osd} keeps distilling the draft model on the queries that a serving system receives, with gradient steps on past queries.
It adapts the drafter to the distribution of the queries, between responses.
Our drafter adapts within the response, after every verification, with an exact update of its closed-form solution.

\paragraph{Drafting from the context.}
Training-free approaches propose continuations copied from the prompt and the generation \citep{saxena2023pld, fu2024lookahead, luo2025tokenrecycling, hu2025samdecoding}, or retrieved from a corpus \citep{he2024rest}.
They need no training either, but they only propose exact copies of earlier $n$-grams, so their gains concentrate on text that repeats its context \citep{xia2024specbench}, and several of them are restricted to greedy decoding.
Our drafter also learns from the context, but it predicts features with a kernel, so it generalizes from similar contexts instead of exact matches, and it applies to sampling.

%% file: 06.experiments.tex
\section{Experiments} \label{sec:experiments}

We compare JIT with trained and training-free draft models on seven target models and ten datasets under sampling (Section~\ref{sec:experiments-setup}), report their speedups and mean accepted lengths (Section~\ref{sec:experiments-results}), and measure the contribution of each design choice of our drafter with ablations (Section~\ref{sec:experiments-ablations}).

\subsection{Hyperparameters} \label{sec:experiments-hyperparameters}

The ridge coefficient is $\lambda = 100$ and the budget is $\omega = 2 h$.\footnote{Both values were fixed with a small sweep on a single target model, Qwen3-0.6B, and a few prompts, and are kept for every target model.}
The token scale $\beta$ and the scales $\sigma$ and $\alpha$ of the kernel are computed from the prompt, once per generation.

\paragraph{Token scale.}
The entries of the embeddings are much smaller than those of the features in the target models that we use.
Without a scale, the ridge penalty crushes the weights of the token block, and the regressor ignores the token.
We therefore set $\beta$ from the features of the prompt $\vx \in V^n$ and from the embedding table, so that the embeddings have the mean squared norm of the features:
\[
    \beta^2 = \frac{\frac{1}{n} \sum_{i \in [n]} \| \vf_\text{dec.}(\vx_{<i+1}) \|_2^2}{\frac{1}{|V|} \sum_{y \in V} \| \vf_\text{emb}(y) \|_2^2}.
\]

\paragraph{Bandwidth and amplitude.}
The bandwidth $\sigma$ sets the distance over which the Gaussian part decays, and the amplitude $\alpha$ its weight against the linear part; both depend on the size of the inputs, and thus on the target model.
Given a prompt of $n$ tokens, we set them from the $n - 1$ inputs $\mZ_j$ of the prompt pairs, with $\bar{\vz}$ their mean,
\begin{align*}
    \sigma^2 &= \frac{1}{n - 1} \sum_{j=1}^{n - 1} \| \mZ_j - \bar{\vz} \|_2^2, \\
    \alpha &= \frac{1}{n - 1} \sum_{j=1}^{n - 1} \| \mZ_j \|_2^2.
\end{align*}
Both scales stay fixed during the generation, since changing them would change every entry of $\mD$, and $\mP$ would have to be computed again from scratch.

\subsection{Setup} \label{sec:experiments-setup}

\paragraph{Datasets.}
We evaluate on two groups of datasets.
The short group contains the six tasks of Spec-Bench \citep{xia2024specbench}, with $80$ prompts each: multi-turn conversation (MT-Bench, \citealp{zheng2023mtbench}), translation (WMT14, \citealp{bojar2014wmt}), summarization (CNN/DM, \citealp{hermann2015cnndm, nallapati2016cnndm}), question answering (NQ, \citealp{kwiatkowski2019naturalquestions}), mathematical reasoning (GSM8K, \citealp{cobbe2021gsm8k}) and retrieval-augmented generation (RAG), on questions of NQ with passages retrieved by DPR \citep{karpukhin2020dpr}, completed with the $164$ prompts of HumanEval \citep{chen2021humaneval} for code generation, as in EAGLE \citep{li2024eagle}.
The long group contains the reasoning generations of competition mathematics and programming: $80$ problems sampled uniformly from MATH-500 \citep{hendrycks2021math, lightman2024verify}, the $60$ problems of AIME 2024 and 2025,\footnote{\url{https://huggingface.co/datasets/HuggingFaceH4/aime_2024} and \url{https://huggingface.co/datasets/MathArena/aime_2025}.} and the $175$ problems of the latest release of LiveCodeBench (LCB, \citealp{jain2025livecodebench}), from contests of January to April 2025.
Unlike Spec-Bench, which stops after $1024$ tokens, the generation stops at an end-of-sequence token, or after $16{,}384$ new tokens.
The two turns of MT-Bench are generated as two prompts, and the regressor is fitted from scratch on each of them.

\paragraph{Models.}
Three target models have public draft models for the trained baselines: Qwen3-8B \citep{yang2025qwen3}, with EAGLE and EAGLE-3 checkpoints released by a third party,\footnote{\url{https://huggingface.co/Tengyunw/qwen3_8b_eagle2_v0} and \url{https://huggingface.co/Tengyunw/qwen3_8b_eagle3}.} Qwen3-32B, with a third-party EAGLE-3 checkpoint,\footnote{\url{https://huggingface.co/AngelSlim/Qwen3-32B_eagle3}.} and DeepSeek-R1-Distill-Llama-8B \citep{guo2025deepseekr1}, with the official EAGLE-3 checkpoint.
Three others have none: SmolLM3-3B,\footnote{\url{https://huggingface.co/HuggingFaceTB/SmolLM3-3B}.} Phi-4-reasoning-plus (14B, \citealp{abdin2025phi4reasoning}) and DeepSeek-R1-Distill-Llama-70B.
We also evaluate Qwen3-0.6B, the smallest Qwen3 model, as a small target model, on which the cost of drafting weighs the most \citep{mainardi2026empirical}.
All of them are reasoning models, and they think on every dataset.

\paragraph{Baselines.}
EAGLE-2 \citep{li2024eagle2} and EAGLE-3 \citep{li2025eagle3} draft with their trained draft models, at the depths of their evaluation, $\gamma = 6$ and $\gamma = 8$.
Speculative sampling (SpS) \citep{leviathan2023speculativedecoding} drafts with Qwen3-0.6B, the smallest model of the Qwen3 family, with $\gamma = 6$, and only applies to the Qwen3 targets.
These three baselines and our drafter build the dynamic draft tree of Section~\ref{sec:background-eagle2}, with $b = 10$ and $m = 59$.
PLD \citep{saxena2023pld} and SAM-D \citep{hu2025samdecoding} need no training: they copy a chain of tokens from the prompt and the response, PLD after the earliest match of the last $n \leq 3$ tokens, with at most $10$ draft tokens, and SAM-D after the longest suffix found by its automaton of the current prompt and response, without its static corpus and its auxiliary draft model.
All the baselines remain exact under sampling.
Our drafter uses the hyperparameters of Section~\ref{sec:experiments-hyperparameters}, with $\gamma \in \{4, 6, 8\}$.

\paragraph{Decoding.}
Each target model is sampled at the temperature of its released generation configuration, $0.8$ for Phi-4-reasoning-plus and $0.6$ for the other models, without top-$k$ and top-$p$ truncation.
The prompts are formatted with the chat template of each model, without a system prompt of our own, and the questions of GSM8K, MATH-500 and AIME end with the chain-of-thought instruction recommended for DeepSeek-R1 \citep{guo2025deepseekr1}.

\paragraph{Implementation and metrics.}
All the methods share one PyTorch implementation of the target model and the verification, without compilation or CUDA graphs, and the baselines follow their official implementations.
The target models run in bfloat16 on H100 GPUs with a batch size of one: one GPU up to 14B parameters, two for Qwen3-32B, and four for DeepSeek-R1-Distill-Llama-70B.
Following Spec-Bench, the wall time of a turn goes from the start of its prefill to its last token.
The throughput of a prompt is its number of new tokens divided by its wall time, and the speedup of a method on a dataset is the ratio of its mean throughput to that of autoregressive decoding.
The mean accepted length $\tau$ counts the tokens produced per forward pass of the target model after the prefill, accepted draft tokens and bonus token included.
We also validate our results in SGLang \citep{zheng2024sglang}, a serving engine optimized with CUDA graphs, in which we implement JIT and compare it with its own implementation of EAGLE-3, with the same draft tree construction, on MT-Bench, HumanEval, MATH-500 and AIME (Table~\ref{tab:sglang}).
There, JIT uses a budget $\omega = h$ and drafts over the $32$k-token draft vocabulary of the EAGLE-3 checkpoint of each target model, and the comparison follows the same pattern as in Table~\ref{tab:results}.

\subsection{Main Results} \label{sec:experiments-results}

\input{tables/results}

\begin{figure}[t]
    \centering
    \input{figures/i_tau_position}
    \caption{Mean accepted length $\tau$ of every method along the generation, on Qwen3-8B, over the ten datasets together: $\tau$ of the drafting steps whose first new token falls in each bin of output positions. JIT with $\gamma = 6$. Solid lines are the methods without a pre-trained draft model.}
    \label{fig:tau-position}
\end{figure}
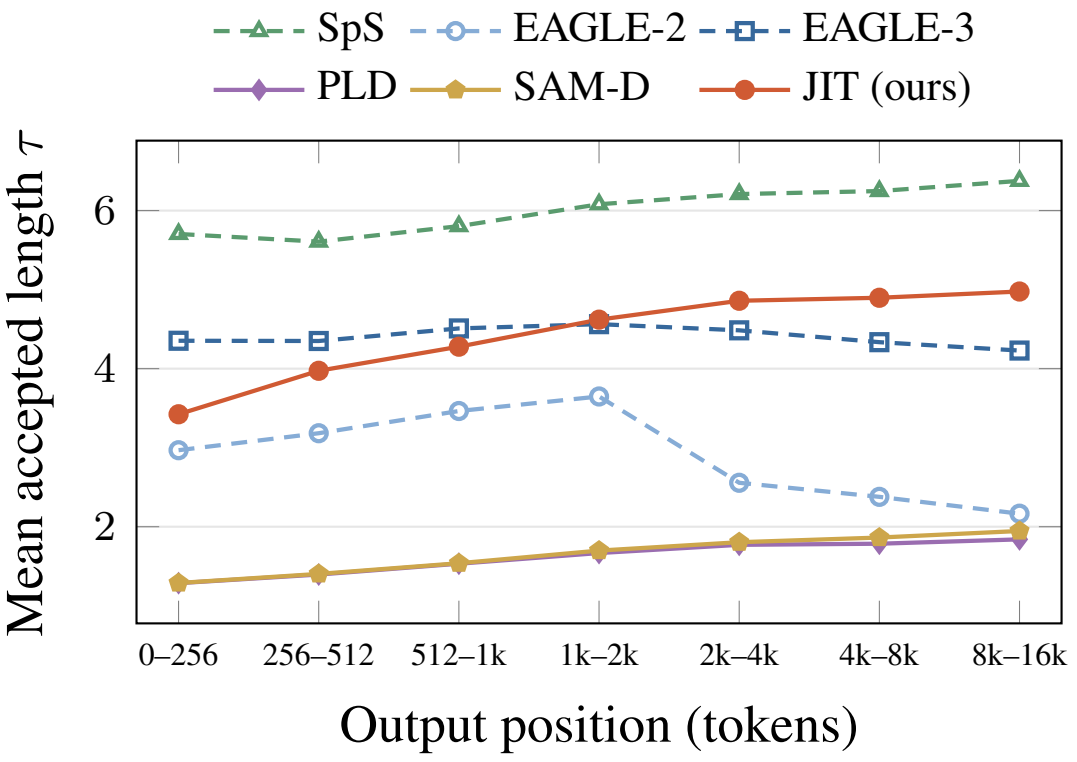

Table~\ref{tab:results} shows the speedup and the mean accepted length of every method, Figure~\ref{fig:speedup-bars} the speedup averaged over the datasets, and Figure~\ref{fig:tau-position} the mean accepted length along the generation on Qwen3-8B.

\paragraph{Training-free drafters.}
PLD and SAM-D are the direct competitors of our drafter, since none of the three needs a pre-trained draft model.
Our drafter is faster than both on every target model: its mean speedup ranges from $2.0\times$ on Phi-4-reasoning-plus to $2.7\times$ on Qwen3-8B, against $1.2\times$ to $1.5\times$ for the copy methods (Figure~\ref{fig:speedup-bars}).
This gap comes from the accepted length, which stays below two tokens per step for the copy methods on almost every dataset, and between three and five for our drafter.

\paragraph{Trained draft models.}
Our drafter is competitive with trained draft models, and its advantage grows with the length of the generation.
When an accurate draft model exists, it remains faster: the official EAGLE-3 checkpoint of DeepSeek-R1-Distill-Llama-8B outperforms our drafter on every dataset.
On Qwen3-8B, the third-party EAGLE-3 checkpoint is faster on most short datasets, but our drafter overtakes it on the three long ones, and on Qwen3-32B, it is faster than EAGLE-3 on every dataset.
SpS reaches the highest accepted length of all the methods, but each level of its tree costs a forward pass of Qwen3-0.6B: it is slower than autoregressive decoding on Qwen3-8B and reaches only $1.6\times$ on Qwen3-32B.

\paragraph{Along the generation.}
Figure~\ref{fig:tau-position} shows why the long generations favor our drafter.
Since it starts the generation with no pairs, its accepted length begins below that of EAGLE-3, but it keeps growing as the pairs accumulate, from $3.4$ over the first $256$ tokens to $5.0$ beyond $8{,}192$ tokens.
In contrast, the accepted length of EAGLE-3 stays between $4.2$ and $4.6$, and our drafter overtakes it after the first thousand tokens, while that of EAGLE-2 falls beyond $2{,}048$ tokens.

\paragraph{Target models without a draft model.}
Our drafter brings the same speedup to target models that have no draft model, whatever their size.
On SmolLM3-3B and DeepSeek-R1-Distill-Llama-70B, it reaches $2.5\times$ and $2.7\times$, and across the Qwen3 family, its speedup barely changes from $0.6$B to $32$B parameters.
In particular, it speeds up Qwen3-0.6B as much as the larger targets, although the cost of drafting cancels the gains of draft models on such small targets \citep{mainardi2026empirical}, and the copy methods reach only $1.4\times$ on it.

\paragraph{Draft depth.}
Finally, the speedup of our drafter depends little on the depth $\gamma$ of its tree: on every target model, the mean speedups with $\gamma = 4$, $6$ and $8$ differ by less than $0.2$, and $\gamma = 6$ gives the best one on five of the seven targets.

\input{tables/sglang}

\subsection{Ablations} \label{sec:experiments-ablations}

\input{tables/ablations}

\begin{figure}[t]
    \centering
    \input{figures/h_ablation_position}
    \caption{Mean accepted length $\tau$ of our drafter and of two of its ablations along the generation, on Qwen3-8B with $\gamma = 6$, over MT-Bench, HumanEval, MATH-500 and AIME together: $\tau$ of the drafting steps whose first new token falls in each bin of output positions.}
    \label{fig:ablation-position}
\end{figure}
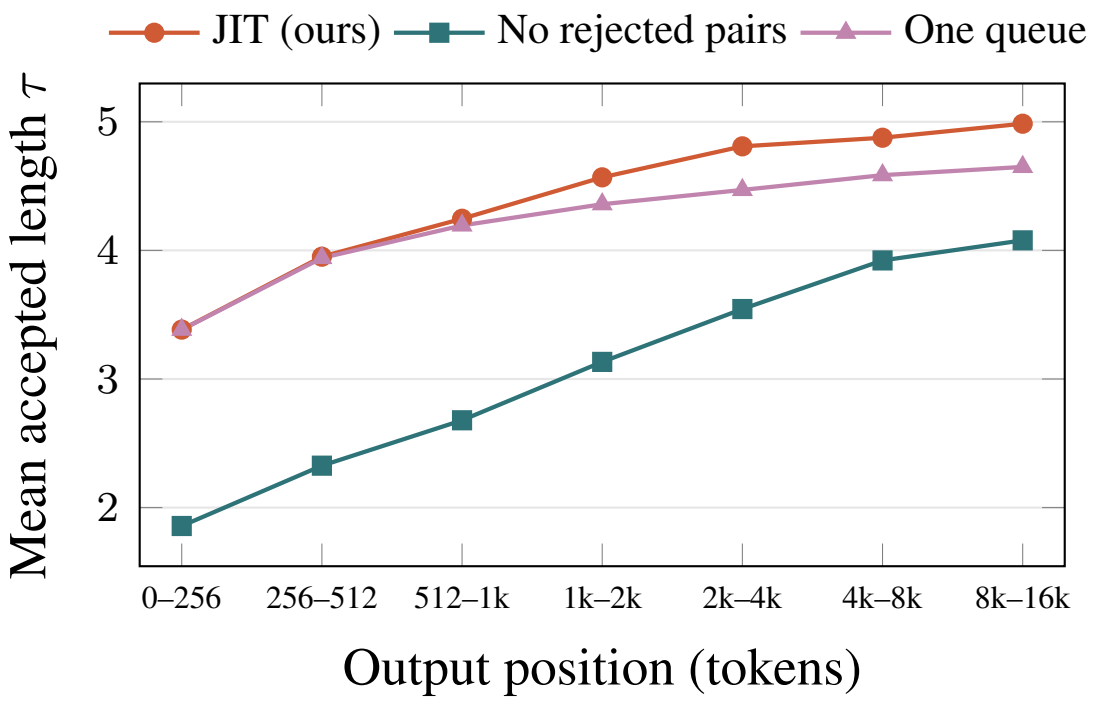

To measure the contribution of each design choice of our drafter, we remove them one at a time and compare the resulting variants with the full drafter on Qwen3-8B with $\gamma = 6$ (Table~\ref{tab:ablations}).
We run these variants on two short datasets, MT-Bench and HumanEval, and on two long ones, MATH-500 and AIME, on which the full drafter reaches a mean speedup of $2.65$ and a mean accepted length of $4.53$.

\paragraph{Learning during the generation.}
Our drafter learns from the current generation only, which raises the question of whether a regressor trained on other generations could be reused instead.
To test this, we train the regressor on the generation of the previous prompt of the dataset, and then freeze it while drafting for the current prompt.
The frozen regressor reaches a mean accepted length of only $1.68$ and a mean speedup of $1.10$, and it is even slower than autoregressive decoding on AIME.
Hence, what the regressor learns on one generation hardly transfers to the next one, and the drafter has to keep learning during the generation.

\paragraph{Nonlinear regressor.}
The kernel allows the effect of a token on the features to depend on its context (Section~\ref{sec:method-regressor}).
To assess this choice, we replace the kernel regressor with a linear one, which uses the identity map and computes the primal solution of the ridge loss of Section~\ref{sec:method-regressor}, updated by recursive least squares \citep{plackett1950leastsquares} as the pairs arrive.
Since the cost of this solution does not depend on the number of pairs, the linear regressor keeps every pair, without a budget.
Despite this larger memory of pairs, it lowers the mean accepted length from $4.53$ to $3.18$, and the mean speedup from $2.65$ to $2.06$.

\paragraph{Rejected pairs.}
Rejected pairs make up most of the new pairs of a step, and they are computed at no extra forward pass of the target model.
When the regressor learns from the accepted pairs only, the mean accepted length drops to $3.18$ and the mean speedup to $1.97$.
Figure~\ref{fig:ablation-position} shows that this loss is largest at the start of the generation, where the accepted length falls from $3.38$ to $1.86$ over the first $256$ tokens.
The gap narrows as the accepted pairs accumulate, but it does not close: beyond $8{,}192$ tokens, the accepted length is still $4.08$ against $4.99$.
This demonstrates that the rejected pairs amortize the effect of the cold/slow start at the beginning of the generation.

\paragraph{Two queues.}
Finally, our drafter keeps the accepted and the rejected pairs in two separate queues (Section~\ref{sec:optimization-budget}).
With a single queue, the regressor forgets its oldest pairs whatever their kind.
Since each step adds about ten times more rejected pairs than accepted ones, the accepted pairs that remain in the queue cover a much shorter context: the last few hundred positions of the sequence, instead of the last $\omega / 2 = 4{,}096$ positions with two queues.
As a result, the two variants coincide over the first $512$ tokens, before the budget fills, and then diverge: beyond $8{,}192$ tokens, the accepted length is $4.65$ with a single queue against $4.99$ with two, and the mean speedup drops from $2.65$ to $2.55$.

%% file: tables/results.tex
\begin{table*}[!t]
    \centering
    \scriptsize
    \setlength{\tabcolsep}{3pt}
    \resizebox{\textwidth}{!}{%
    \begin{tabular}{lcccccccccc}
        \toprule
        Method & MT-Bench & WMT14 & CNN/DM & NQ & GSM8K & RAG & HumanEval & MATH-500 & AIME & LCB \\
        \midrule
        \multicolumn{11}{l}{\textbf{Qwen3-8B}} \\
        SpS & 0.81 (5.56) & 0.88 (5.69) & 0.79 (4.86) & 0.77 (5.40) & 0.95 (6.33) & 0.76 (5.33) & 0.90 (6.26) & 1.00 (6.47) & 0.90 (6.38) & 0.90 (6.17) \\
        EAGLE-2 & 2.09 (3.02) & 2.37 (3.19) & 2.34 (3.01) & 2.28 (3.10) & 2.39 (3.24) & 2.35 (3.37) & 2.04 (2.89) & 1.98 (2.68) & 1.35 (2.49) & 1.43 (2.39) \\
        EAGLE-3 & \textbf{2.96} (4.51) & 2.61 (3.89) & 2.67 (3.92) & \textbf{2.99} (4.49) & \textbf{3.33} (4.91) & \textbf{3.08} (4.61) & \textbf{3.11} (4.83) & 2.58 (4.27) & 2.17 (4.21) & 2.46 (4.29) \\
        \addlinespace[2pt]
        \arrayrulecolor{oursborder}\specialrule{0.6pt}{0pt}{0pt}\arrayrulecolor{black}
        \multicolumn{1}{!{\color{oursborder}\vrule width 0.6pt}l}{PLD} & 1.36 (1.49) & 1.58 (1.56) & 1.40 (1.31) & 1.46 (1.70) & 1.57 (1.69) & 1.39 (1.48) & 1.48 (1.69) & 1.47 (1.70) & 1.28 (1.77) & \multicolumn{1}{c!{\color{oursborder}\vrule width 0.6pt}}{1.33 (1.72)} \\
        \multicolumn{1}{!{\color{oursborder}\vrule width 0.6pt}l}{SAM-D} & 1.42 (1.51) & 1.58 (1.56) & 1.42 (1.32) & 1.43 (1.43) & 1.62 (1.75) & 1.39 (1.45) & 1.54 (1.75) & 1.48 (1.76) & 1.34 (1.84) & \multicolumn{1}{c!{\color{oursborder}\vrule width 0.6pt}}{1.36 (1.79)} \\
        \rowcolor{oursrow} \multicolumn{1}{!{\color{oursborder}\vrule width 0.6pt}l}{JIT, $\gamma = 4$} & 2.62 (3.68) & 2.95 (3.70) & \textbf{2.71} (3.27) & 2.69 (3.57) & 2.87 (4.02) & 2.48 (3.58) & 2.60 (4.06) & 2.32 (4.10) & 2.30 (4.20) & \multicolumn{1}{c!{\color{oursborder}\vrule width 0.6pt}}{2.51 (4.24)} \\
        \rowcolor{oursrow} \multicolumn{1}{!{\color{oursborder}\vrule width 0.6pt}l}{JIT, $\gamma = 6$} & 2.62 (4.06) & \textbf{3.04} (4.06) & 2.64 (3.39) & 2.67 (4.43) & 2.95 (4.48) & 2.52 (3.83) & 2.72 (4.58) & \textbf{2.78} (4.65) & \textbf{2.49} (4.82) & \multicolumn{1}{c!{\color{oursborder}\vrule width 0.6pt}}{\textbf{2.64} (4.82)} \\
        \rowcolor{oursrow} \multicolumn{1}{!{\color{oursborder}\vrule width 0.6pt}l}{JIT, $\gamma = 8$} & 2.52 (4.10) & 2.93 (4.11) & 2.51 (3.47) & 2.58 (4.33) & 2.84 (4.63) & 2.40 (3.89) & 2.68 (4.95) & 2.67 (4.76) & 2.43 (5.02) & \multicolumn{1}{c!{\color{oursborder}\vrule width 0.6pt}}{2.62 (5.06)} \\
        \arrayrulecolor{oursborder}\specialrule{0.6pt}{0pt}{0pt}\arrayrulecolor{black}
        \midrule
        \multicolumn{11}{l}{\textbf{DeepSeek-R1-Distill-Llama-8B}} \\
        EAGLE-3 & \textbf{3.54} (5.52) & \textbf{2.70} (4.51) & \textbf{2.92} (4.73) & \textbf{2.80} (4.76) & \textbf{3.75} (6.44) & \textbf{2.91} (4.93) & \textbf{3.42} (5.82) & \textbf{3.78} (6.49) & \textbf{2.74} (6.03) & \textbf{2.52} (5.15) \\
        \addlinespace[2pt]
        \arrayrulecolor{oursborder}\specialrule{0.6pt}{0pt}{0pt}\arrayrulecolor{black}
        \multicolumn{1}{!{\color{oursborder}\vrule width 0.6pt}l}{PLD} & 1.50 (1.52) & 1.38 (1.41) & 1.35 (1.30) & 1.28 (1.28) & 1.47 (1.55) & 1.30 (1.31) & 1.37 (1.61) & 1.37 (1.71) & 1.09 (1.71) & \multicolumn{1}{c!{\color{oursborder}\vrule width 0.6pt}}{1.10 (1.66)} \\
        \multicolumn{1}{!{\color{oursborder}\vrule width 0.6pt}l}{SAM-D} & 1.51 (1.54) & 1.46 (1.43) & 1.36 (1.29) & 1.38 (1.53) & 1.46 (1.56) & 1.33 (1.36) & 1.40 (1.62) & 1.33 (1.78) & 1.11 (1.78) & \multicolumn{1}{c!{\color{oursborder}\vrule width 0.6pt}}{1.10 (1.69)} \\
        \rowcolor{oursrow} \multicolumn{1}{!{\color{oursborder}\vrule width 0.6pt}l}{JIT, $\gamma = 4$} & 2.46 (3.57) & 2.43 (3.38) & 2.26 (3.17) & 2.17 (3.15) & 2.55 (3.84) & 2.22 (3.27) & 2.32 (3.92) & 2.46 (4.04) & 1.90 (4.06) & \multicolumn{1}{c!{\color{oursborder}\vrule width 0.6pt}}{1.93 (4.03)} \\
        \rowcolor{oursrow} \multicolumn{1}{!{\color{oursborder}\vrule width 0.6pt}l}{JIT, $\gamma = 6$} & 2.32 (4.04) & 2.22 (3.56) & 2.09 (3.31) & 2.04 (3.28) & 2.53 (4.25) & 2.08 (3.41) & 2.31 (4.46) & 2.50 (4.53) & 2.02 (4.59) & \multicolumn{1}{c!{\color{oursborder}\vrule width 0.6pt}}{1.99 (4.54)} \\
        \rowcolor{oursrow} \multicolumn{1}{!{\color{oursborder}\vrule width 0.6pt}l}{JIT, $\gamma = 8$} & 2.33 (4.03) & 2.23 (3.67) & 2.03 (3.32) & 1.90 (3.20) & 2.45 (4.37) & 2.03 (3.97) & 2.26 (4.61) & 2.41 (4.72) & 1.98 (4.76) & \multicolumn{1}{c!{\color{oursborder}\vrule width 0.6pt}}{1.97 (4.73)} \\
        \arrayrulecolor{oursborder}\specialrule{0.6pt}{0pt}{0pt}\arrayrulecolor{black}
        \midrule
        \multicolumn{11}{l}{\textbf{Qwen3-32B}} \\
        SpS & 1.55 (5.07) & 1.71 (5.25) & 1.38 (4.48) & 1.41 (4.82) & 1.84 (6.04) & 1.47 (4.81) & 1.64 (5.61) & 1.81 (6.22) & 1.71 (6.09) & 1.44 (5.61) \\
        EAGLE-3 & 1.78 (2.76) & 1.63 (2.54) & 1.54 (2.31) & 1.66 (2.58) & 2.11 (3.05) & 1.79 (2.52) & 1.92 (2.88) & 2.19 (3.05) & 1.91 (2.98) & 1.58 (2.70) \\
        \addlinespace[2pt]
        \arrayrulecolor{oursborder}\specialrule{0.6pt}{0pt}{0pt}\arrayrulecolor{black}
        \multicolumn{1}{!{\color{oursborder}\vrule width 0.6pt}l}{PLD} & 1.21 (1.40) & 1.43 (1.45) & 1.18 (1.28) & 1.18 (1.33) & 1.33 (1.56) & 1.22 (1.36) & 1.28 (1.53) & 1.26 (1.62) & 1.21 (1.65) & \multicolumn{1}{c!{\color{oursborder}\vrule width 0.6pt}}{1.07 (1.51)} \\
        \multicolumn{1}{!{\color{oursborder}\vrule width 0.6pt}l}{SAM-D} & 1.16 (1.40) & 1.21 (1.44) & 1.03 (1.26) & 1.38 (1.70) & 1.38 (1.55) & 1.25 (1.34) & 1.32 (1.54) & 1.36 (1.66) & 1.32 (1.72) & \multicolumn{1}{c!{\color{oursborder}\vrule width 0.6pt}}{1.09 (1.54)} \\
        \rowcolor{oursrow} \multicolumn{1}{!{\color{oursborder}\vrule width 0.6pt}l}{JIT, $\gamma = 4$} & 2.57 (3.41) & 2.91 (3.51) & 2.40 (3.14) & 2.47 (3.48) & 2.76 (3.74) & 2.46 (3.28) & 2.51 (3.64) & 2.67 (3.91) & 2.51 (4.01) & \multicolumn{1}{c!{\color{oursborder}\vrule width 0.6pt}}{2.15 (3.81)} \\
        \rowcolor{oursrow} \multicolumn{1}{!{\color{oursborder}\vrule width 0.6pt}l}{JIT, $\gamma = 6$} & \textbf{2.62} (3.65) & \textbf{3.00} (3.79) & \textbf{2.41} (3.29) & \textbf{2.50} (3.70) & \textbf{2.84} (4.04) & \textbf{2.47} (3.43) & \textbf{2.53} (3.87) & \textbf{2.80} (4.28) & \textbf{2.70} (4.47) & \multicolumn{1}{c!{\color{oursborder}\vrule width 0.6pt}}{\textbf{2.25} (4.09)} \\
        \rowcolor{oursrow} \multicolumn{1}{!{\color{oursborder}\vrule width 0.6pt}l}{JIT, $\gamma = 8$} & 2.56 (3.64) & 2.97 (3.93) & 2.36 (3.34) & 2.44 (3.59) & 2.72 (4.04) & 2.46 (3.54) & 2.43 (3.88) & 2.77 (4.40) & 2.64 (4.52) & \multicolumn{1}{c!{\color{oursborder}\vrule width 0.6pt}}{2.15 (4.08)} \\
        \arrayrulecolor{oursborder}\specialrule{0.6pt}{0pt}{0pt}\arrayrulecolor{black}
        \midrule
        \multicolumn{11}{l}{\textbf{Qwen3-0.6B}} \\
        \addlinespace[2pt]
        \arrayrulecolor{oursborder}\specialrule{0.6pt}{0pt}{0pt}\arrayrulecolor{black}
        \multicolumn{1}{!{\color{oursborder}\vrule width 0.6pt}l}{PLD} & 1.35 (1.62) & 1.26 (1.49) & 1.13 (1.31) & 1.17 (1.35) & 1.40 (1.83) & 1.42 (1.61) & 1.46 (1.79) & 1.37 (1.80) & 1.56 (1.92) & \multicolumn{1}{c!{\color{oursborder}\vrule width 0.6pt}}{1.39 (1.84)} \\
        \multicolumn{1}{!{\color{oursborder}\vrule width 0.6pt}l}{SAM-D} & 1.31 (1.68) & 1.29 (1.66) & 1.08 (1.30) & 1.09 (1.31) & 1.42 (1.87) & 1.40 (1.59) & 1.42 (1.86) & 1.60 (1.88) & 1.74 (2.04) & \multicolumn{1}{c!{\color{oursborder}\vrule width 0.6pt}}{1.52 (1.94)} \\
        \rowcolor{oursrow} \multicolumn{1}{!{\color{oursborder}\vrule width 0.6pt}l}{JIT, $\gamma = 4$} & 2.54 (3.69) & 2.48 (3.41) & 2.31 (3.15) & 2.39 (3.28) & 2.83 (4.04) & 2.61 (3.55) & 2.76 (4.00) & 2.67 (4.04) & 2.72 (4.08) & \multicolumn{1}{c!{\color{oursborder}\vrule width 0.6pt}}{2.59 (4.02)} \\
        \rowcolor{oursrow} \multicolumn{1}{!{\color{oursborder}\vrule width 0.6pt}l}{JIT, $\gamma = 6$} & 2.54 (4.03) & 2.27 (3.66) & 2.09 (3.31) & 2.29 (3.47) & 2.85 (4.56) & 2.57 (3.94) & 2.82 (4.51) & 2.85 (4.62) & 2.85 (4.70) & \multicolumn{1}{c!{\color{oursborder}\vrule width 0.6pt}}{2.75 (4.53)} \\
        \rowcolor{oursrow} \multicolumn{1}{!{\color{oursborder}\vrule width 0.6pt}l}{JIT, $\gamma = 8$} & \textbf{2.69} (4.24) & \textbf{2.63} (3.81) & \textbf{2.31} (3.35) & \textbf{2.40} (3.50) & \textbf{3.09} (4.80) & \textbf{2.75} (4.06) & \textbf{3.04} (4.74) & \textbf{2.96} (4.81) & \textbf{3.08} (4.88) & \multicolumn{1}{c!{\color{oursborder}\vrule width 0.6pt}}{\textbf{2.77} (4.74)} \\
        \arrayrulecolor{oursborder}\specialrule{0.6pt}{0pt}{0pt}\arrayrulecolor{black}
        \midrule
        \multicolumn{11}{l}{\textbf{SmolLM3-3B}} \\
        \addlinespace[2pt]
        \arrayrulecolor{oursborder}\specialrule{0.6pt}{0pt}{0pt}\arrayrulecolor{black}
        \multicolumn{1}{!{\color{oursborder}\vrule width 0.6pt}l}{PLD} & 1.46 (1.84) & 1.52 (1.49) & 1.33 (1.30) & 1.32 (1.86) & 1.42 (1.46) & 1.38 (1.91) & 1.45 (1.83) & 1.37 (1.60) & 1.11 (1.66) & \multicolumn{1}{c!{\color{oursborder}\vrule width 0.6pt}}{1.02 (1.76)} \\
        \multicolumn{1}{!{\color{oursborder}\vrule width 0.6pt}l}{SAM-D} & 1.59 (1.75) & 1.54 (1.95) & 1.28 (1.30) & \textbf{2.54} (3.08) & 1.44 (1.49) & 1.63 (2.40) & 1.47 (1.76) & 1.37 (1.67) & 1.16 (1.69) & \multicolumn{1}{c!{\color{oursborder}\vrule width 0.6pt}}{1.13 (1.90)} \\
        \rowcolor{oursrow} \multicolumn{1}{!{\color{oursborder}\vrule width 0.6pt}l}{JIT, $\gamma = 4$} & 2.51 (3.55) & 2.74 (3.67) & \textbf{2.39} (3.02) & 2.43 (3.79) & \textbf{2.85} (3.58) & 2.38 (3.67) & 2.68 (3.89) & 2.75 (3.81) & 1.96 (3.77) & \multicolumn{1}{c!{\color{oursborder}\vrule width 0.6pt}}{2.07 (3.96)} \\
        \rowcolor{oursrow} \multicolumn{1}{!{\color{oursborder}\vrule width 0.6pt}l}{JIT, $\gamma = 6$} & \textbf{2.57} (3.81) & \textbf{2.75} (3.67) & 2.32 (3.12) & 2.40 (4.36) & 2.78 (3.80) & \textbf{2.47} (3.80) & \textbf{2.73} (4.31) & \textbf{2.76} (4.16) & \textbf{2.18} (4.15) & \multicolumn{1}{c!{\color{oursborder}\vrule width 0.6pt}}{2.22 (4.39)} \\
        \rowcolor{oursrow} \multicolumn{1}{!{\color{oursborder}\vrule width 0.6pt}l}{JIT, $\gamma = 8$} & 2.50 (4.42) & 2.71 (3.76) & 2.25 (3.17) & 2.42 (5.30) & 2.68 (3.88) & 2.34 (3.92) & 2.64 (4.75) & 2.72 (4.25) & 2.11 (4.25) & \multicolumn{1}{c!{\color{oursborder}\vrule width 0.6pt}}{\textbf{2.23} (4.47)} \\
        \arrayrulecolor{oursborder}\specialrule{0.6pt}{0pt}{0pt}\arrayrulecolor{black}
        \midrule
        \multicolumn{11}{l}{\textbf{Phi-4-reasoning-plus}} \\
        \addlinespace[2pt]
        \arrayrulecolor{oursborder}\specialrule{0.6pt}{0pt}{0pt}\arrayrulecolor{black}
        \multicolumn{1}{!{\color{oursborder}\vrule width 0.6pt}l}{PLD} & 1.06 (1.50) & 1.39 (1.71) & 1.39 (1.76) & 1.09 (1.54) & 1.36 (1.65) & 1.43 (1.89) & 1.27 (1.60) & 1.19 (1.59) & 0.94 (1.51) & \multicolumn{1}{c!{\color{oursborder}\vrule width 0.6pt}}{0.87 (1.43)} \\
        \multicolumn{1}{!{\color{oursborder}\vrule width 0.6pt}l}{SAM-D} & 1.13 (1.55) & 1.46 (1.75) & 1.59 (1.91) & 1.15 (1.56) & 1.47 (1.68) & 1.52 (1.95) & 1.36 (1.63) & 1.23 (1.59) & 0.97 (1.55) & \multicolumn{1}{c!{\color{oursborder}\vrule width 0.6pt}}{0.88 (1.45)} \\
        \rowcolor{oursrow} \multicolumn{1}{!{\color{oursborder}\vrule width 0.6pt}l}{JIT, $\gamma = 4$} & 1.80 (3.56) & 2.10 (3.80) & 1.99 (3.55) & 1.83 (3.61) & 2.33 (3.84) & 1.94 (3.74) & 2.01 (3.72) & 2.14 (3.79) & 1.67 (3.73) & \multicolumn{1}{c!{\color{oursborder}\vrule width 0.6pt}}{1.53 (3.49)} \\
        \rowcolor{oursrow} \multicolumn{1}{!{\color{oursborder}\vrule width 0.6pt}l}{JIT, $\gamma = 6$} & \textbf{1.83} (3.89) & 2.23 (4.24) & \textbf{2.04} (3.91) & \textbf{1.88} (3.90) & 2.44 (4.30) & \textbf{2.05} (4.20) & \textbf{2.08} (4.10) & \textbf{2.20} (4.23) & \textbf{1.71} (4.05) & \multicolumn{1}{c!{\color{oursborder}\vrule width 0.6pt}}{\textbf{1.56} (3.71)} \\
        \rowcolor{oursrow} \multicolumn{1}{!{\color{oursborder}\vrule width 0.6pt}l}{JIT, $\gamma = 8$} & 1.80 (3.99) & \textbf{2.24} (4.45) & 2.01 (4.02) & 1.82 (4.00) & \textbf{2.45} (4.48) & 2.03 (4.41) & 2.07 (4.29) & 2.19 (4.38) & 1.68 (4.17) & \multicolumn{1}{c!{\color{oursborder}\vrule width 0.6pt}}{1.52 (3.78)} \\
        \arrayrulecolor{oursborder}\specialrule{0.6pt}{0pt}{0pt}\arrayrulecolor{black}
        \midrule
        \multicolumn{11}{l}{\textbf{DeepSeek-R1-Distill-Llama-70B}} \\
        \addlinespace[2pt]
        \arrayrulecolor{oursborder}\specialrule{0.6pt}{0pt}{0pt}\arrayrulecolor{black}
        \multicolumn{1}{!{\color{oursborder}\vrule width 0.6pt}l}{PLD} & 1.25 (1.39) & 1.36 (1.39) & 1.20 (1.29) & 1.17 (1.24) & 1.34 (1.46) & 1.20 (1.29) & 1.29 (1.48) & 1.41 (1.66) & 1.29 (1.65) & \multicolumn{1}{c!{\color{oursborder}\vrule width 0.6pt}}{1.17 (1.55)} \\
        \multicolumn{1}{!{\color{oursborder}\vrule width 0.6pt}l}{SAM-D} & 1.55 (1.59) & 1.37 (1.39) & 1.19 (1.27) & 1.17 (1.25) & 1.35 (1.47) & 1.21 (1.30) & 1.30 (1.49) & 1.41 (1.69) & 1.31 (1.70) & \multicolumn{1}{c!{\color{oursborder}\vrule width 0.6pt}}{1.19 (1.58)} \\
        \rowcolor{oursrow} \multicolumn{1}{!{\color{oursborder}\vrule width 0.6pt}l}{JIT, $\gamma = 4$} & 2.49 (3.50) & 2.68 (3.31) & 2.49 (3.24) & 2.43 (3.16) & 2.80 (3.74) & 2.46 (3.24) & 2.67 (3.84) & 2.76 (3.96) & 2.48 (3.96) & \multicolumn{1}{c!{\color{oursborder}\vrule width 0.6pt}}{2.44 (4.00)} \\
        \rowcolor{oursrow} \multicolumn{1}{!{\color{oursborder}\vrule width 0.6pt}l}{JIT, $\gamma = 6$} & \textbf{2.52} (3.57) & \textbf{2.77} (3.52) & \textbf{2.53} (3.38) & \textbf{2.45} (3.29) & \textbf{2.95} (4.01) & \textbf{2.50} (3.38) & \textbf{2.82} (4.19) & \textbf{2.92} (4.43) & \textbf{2.69} (4.45) & \multicolumn{1}{c!{\color{oursborder}\vrule width 0.6pt}}{\textbf{2.57} (4.42)} \\
        \rowcolor{oursrow} \multicolumn{1}{!{\color{oursborder}\vrule width 0.6pt}l}{JIT, $\gamma = 8$} & 2.46 (3.59) & 2.70 (3.52) & 2.42 (3.31) & 2.33 (3.21) & 2.90 (4.13) & 2.39 (3.32) & 2.75 (4.31) & 2.86 (4.53) & 2.65 (4.48) & \multicolumn{1}{c!{\color{oursborder}\vrule width 0.6pt}}{2.56 (4.54)} \\
        \arrayrulecolor{oursborder}\specialrule{0.6pt}{0pt}{0pt}\arrayrulecolor{black}
        \bottomrule
    \end{tabular}}
    \caption{Speedup over autoregressive decoding and, in parentheses, mean accepted length $\tau$ of every method, on every target model and dataset. JIT refers to our method. The best speedup of each model and dataset is in bold. The framed methods need no pre-trained draft model.}
    \label{tab:results}
\end{table*}

%% file: figures/i_tau_position.tex
\begin{tikzpicture}
    \begin{axis}[
        width=\columnwidth, height=0.62\columnwidth,
        xmin=-0.3, xmax=6.3, xtick={0,...,6},
        xticklabels={0--256, 256--512, 512--1k, 1k--2k, 2k--4k, 4k--8k, 8k--16k},
        xlabel={Output position (tokens)}, ylabel={Mean accepted length $\tau$},
        tick label style={font=\scriptsize}, xticklabel style={font=\tiny}, label style={font=\small},
        legend columns=3, legend style={font=\scriptsize, draw=none, fill=none, at={(0.5,1.02)}, anchor=south},
        legend cell align=left,
        ymajorgrids, grid style={gray!20},
    ]
        \addplot[methodsps, densely dashed, mark=triangle, mark options={solid, fill=white}, thick, mark size=1.5pt] coordinates {(0, 5.704) (1, 5.607) (2, 5.803) (3, 6.080) (4, 6.209) (5, 6.247) (6, 6.376)};
        \addlegendentry{SpS}
        \addplot[methodeagletwo, densely dashed, mark=o, mark options={solid, fill=white}, thick, mark size=1.5pt] coordinates {(0, 2.968) (1, 3.183) (2, 3.464) (3, 3.648) (4, 2.556) (5, 2.378) (6, 2.165)};
        \addlegendentry{EAGLE-2}
        \addplot[methodeaglethree, densely dashed, mark=square, mark options={solid, fill=white}, thick, mark size=1.5pt] coordinates {(0, 4.353) (1, 4.350) (2, 4.509) (3, 4.563) (4, 4.485) (5, 4.335) (6, 4.229)};
        \addlegendentry{EAGLE-3}
        \addplot[methodpld, mark=diamond*, thick, mark size=1.5pt] coordinates {(0, 1.286) (1, 1.395) (2, 1.532) (3, 1.667) (4, 1.771) (5, 1.785) (6, 1.840)};
        \addlegendentry{PLD}
        \addplot[methodsamd, mark=pentagon*, thick, mark size=1.5pt] coordinates {(0, 1.288) (1, 1.403) (2, 1.538) (3, 1.698) (4, 1.804) (5, 1.863) (6, 1.946)};
        \addlegendentry{SAM-D}
        \addplot[methodours, mark=*, thick, mark size=1.5pt] coordinates {(0, 3.423) (1, 3.973) (2, 4.278) (3, 4.620) (4, 4.859) (5, 4.897) (6, 4.976)};
        \addlegendentry{JIT (ours)}
    \end{axis}
\end{tikzpicture}

%% file: tables/sglang.tex
\begin{table}[t]
    \centering
    \scriptsize
    \setlength{\tabcolsep}{3pt}
    \resizebox{\columnwidth}{!}{%
    \begin{tabular}{lcccc}
        \toprule
        Method & MT-Bench & HumanEval & MATH-500 & AIME \\
        \midrule
        \multicolumn{5}{l}{\textbf{Qwen3-8B}} \\
        EAGLE-3 & \textbf{2.32} (4.55) & \textbf{2.52} (4.96) & 2.26 (4.27) & 2.04 (4.26) \\
        \rowcolor{oursrow} JIT (ours) & 2.23 (3.74) & 2.45 (4.30) & \textbf{2.45} (4.24) & \textbf{2.43} (4.40) \\
        \midrule
        \multicolumn{5}{l}{\textbf{Qwen3-32B}} \\
        EAGLE-3 & 1.93 (2.85) & 1.99 (2.88) & 2.15 (3.06) & 1.87 (2.97) \\
        \rowcolor{oursrow} JIT (ours) & \textbf{2.53} (3.43) & \textbf{2.61} (3.72) & \textbf{2.91} (4.07) & \textbf{2.75} (4.15) \\
        \midrule
        \multicolumn{5}{l}{\textbf{DeepSeek-R1-Distill-Llama-8B}} \\
        EAGLE-3 & \textbf{2.87} (5.54) & \textbf{3.17} (5.75) & \textbf{3.63} (6.65) & \textbf{3.04} (5.92) \\
        \rowcolor{oursrow} JIT (ours) & 2.12 (3.62) & 2.35 (4.19) & 2.60 (4.39) & 2.46 (4.38) \\
        \bottomrule
    \end{tabular}}
    \caption{Speedup over autoregressive decoding and, in parentheses, mean accepted length $\tau$ of EAGLE-3 and of our drafter served by SGLang. The best speedup of each model and dataset is in bold.}
    \label{tab:sglang}
\end{table}

%% file: tables/ablations.tex
\begin{table}[t]
    \centering
    \scriptsize
    \setlength{\tabcolsep}{3pt}
    \resizebox{\columnwidth}{!}{%
    \begin{tabular}{lcccc}
        \toprule
        Drafter & MT-Bench & HumanEval & MATH-500 & AIME \\
        \midrule
        \rowcolor{oursrow} JIT (ours) & \textbf{2.62} (4.06) & \textbf{2.72} (4.58) & \textbf{2.78} (4.65) & \textbf{2.49} (4.82) \\
        \midrule
        Linear, primal solution & 2.13 (3.06) & 2.20 (3.30) & 2.16 (3.20) & 1.76 (3.16) \\
        Frozen & 1.15 (1.56) & 1.09 (1.74) & 1.21 (1.71) & 0.95 (1.69) \\
        No rejected pairs & 1.74 (2.55) & 2.05 (3.13) & 2.11 (3.32) & 1.98 (3.71) \\
        One queue & 2.61 (3.85) & 2.66 (4.42) & 2.57 (4.41) & 2.36 (4.55) \\
        \bottomrule
    \end{tabular}}
    \caption{Speedup over autoregressive decoding and, in parentheses, mean accepted length $\tau$ of our drafter and of its ablations, on Qwen3-8B with $\gamma = 6$. Linear: linear regressor fitted on every pair using the primal solution. Frozen: each prompt drafted by the regressor as it ended the previous prompt of the dataset, never updated. No rejected pairs: the regressor learns only from the accepted pairs. One queue: one queue of $\omega$ pairs for the accepted and the rejected pairs.}
    \label{tab:ablations}
\end{table}

%% file: figures/h_ablation_position.tex
\begin{tikzpicture}
    \begin{axis}[
        width=\columnwidth, height=0.62\columnwidth,
        xmin=-0.3, xmax=6.3, xtick={0,...,6},
        xticklabels={0--256, 256--512, 512--1k, 1k--2k, 2k--4k, 4k--8k, 8k--16k},
        xlabel={Output position (tokens)}, ylabel={Mean accepted length $\tau$},
        tick label style={font=\scriptsize}, xticklabel style={font=\tiny}, label style={font=\small},
        legend columns=3, legend style={font=\scriptsize, draw=none, fill=none, at={(0.5,1.02)}, anchor=south},
        legend cell align=left,
        ymajorgrids, grid style={gray!20},
    ]
        \addplot[methodours, mark=*, thick, mark size=1.5pt] coordinates {(0, 3.384) (1, 3.951) (2, 4.246) (3, 4.568) (4, 4.809) (5, 4.876) (6, 4.985)};
        \addlegendentry{JIT (ours)}
        \addplot[ablationnorejected, mark=square*, thick, mark size=1.5pt] coordinates {(0, 1.857) (1, 2.326) (2, 2.679) (3, 3.133) (4, 3.544) (5, 3.922) (6, 4.078)};
        \addlegendentry{No rejected pairs}
        \addplot[ablationonequeue, mark=triangle*, thick, mark size=1.5pt] coordinates {(0, 3.383) (1, 3.941) (2, 4.194) (3, 4.359) (4, 4.470) (5, 4.585) (6, 4.649)};
        \addlegendentry{One queue}
p    \end{axis}
\end{tikzpicture}

%% file: 07.conclusion.tex
\section{Conclusion} \label{sec:conclusion}

We introduced a draft model for speculative decoding that learns during the generation, from the exact features that every verification already computes, with a kernel ridge regressor updated exactly at a bounded cost.
It needs no offline training, applies to any target model from its release, and keeps speculative decoding exact.
Across seven target models and ten datasets, it speeds up every target model, outperforms the methods without a pre-trained draft model, and remains competitive with trained draft models, with an accepted length that grows as the response gets longer.
It remains as effective on the smallest target model as on the largest ones, a setting in which the cost of drafting usually cancels the gains of speculative decoding.

\section*{Limitations} \label{sec:limitations}

Our drafter does not always outperform trained draft models: when an accurate trained draft model is available for a target model, as the official EAGLE-3 model for DeepSeek-R1-Distill-Llama-8B, it remains faster.
Moreover, since the regressor starts each generation from the pairs of the prompt only, its accepted length is lowest at the start of the response, so that short responses benefit less from it than long ones.
Finally, the regressor stores matrices of size $\omega \times \omega$ in float64, since float32 makes the updates numerically unstable, and with a budget $\omega$ proportional to $h$, its memory grows with the square of the hidden size of the target model.

\iftaclpubformat
\section*{Acknowledgments} \label{sec:acknowledgments}
This work is supported by the SEMIAMOR (CE23-2023-0005) and InExtenso (ANR-23-IAS1-0004) project grants given by the French National Research Agency (ANR).
This work was granted access to the HPC resources of IDRIS under the allocation 2026-AD011015801R2 made by GENCI.
\fi

%% file: 99.appendix.tex
\section{Derivation of the Update} \label{app:updates}

\begin{figure*}[t]
    \centering
    \resizebox{\textwidth}{!}{\input{figures/g_update}}
    \caption{The update of $\mP$ (Equation~\ref{eq:update-P}) as a correction of rank $k_\text{new} + r$. The terms in $\mU$ add the $k_\text{new}$ new pairs, for which $\bar{\mP}$ is padded with zeros, and the terms in $\mG$ remove the $r$ forgotten pairs, whose rows and columns then become zero and are deleted.}
    \label{fig:g-update}
\end{figure*}
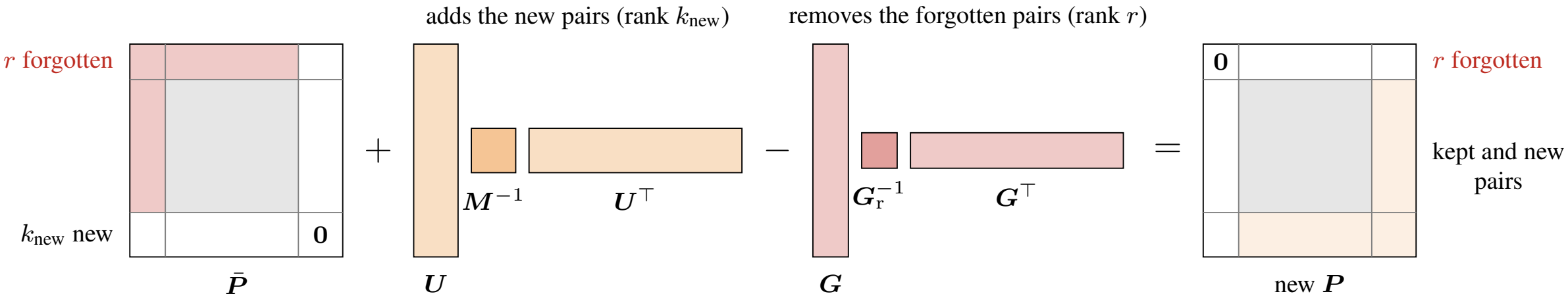

This appendix shows that the update of Section~\ref{sec:optimization-updates}, Equations~(\ref{eq:update-P}) and~(\ref{eq:update-C}), gives the exact ridge solution on the kept and the new pairs.
We first reduce the solution to the inverse of a regularized kernel matrix, then derive the addition and the removal of pairs separately, and finally their composition.
For a set of pairs, we denote by $\mK = \mD + \lambda \mI$ its regularized kernel matrix, and for index sets $\mathrm{a}$ and $\mathrm{b}$ of pairs, by $\mA_{\mathrm{a}\mathrm{b}}$ the block of a matrix $\mA$ with the rows $\mathrm{a}$ and the columns $\mathrm{b}$.

\paragraph{Solution.}
For a map $\phi$ with $d_\phi$ coordinates, let $\mPhi \in \R^{s \times d_\phi}$ stack the rows $\phi(\mZ_j)^\top$, so that $\mD = \mPhi \mPhi^\top$ and $\vd(\vz) = \mPhi \phi(\vz)$.
The ridge loss $\| \mT - \mPhi \mW \|_\mathrm{F}^2 + \lambda \| \mW \|_\mathrm{F}^2$ is minimized by $\mW = (\mPhi^\top \mPhi + \lambda \mI)^{-1} \mPhi^\top \mT$.
Since $\mPhi^\top (\mPhi \mPhi^\top + \lambda \mI) = (\mPhi^\top \mPhi + \lambda \mI) \mPhi^\top$, these weights are also
\[
    \mW = \mPhi^\top (\mD + \lambda \mI)^{-1} \mT = \mPhi^\top \mP \mT = \mPhi^\top \mC,
\]
and the predictions are $\mW^\top \phi(\vz) = \mC^\top \mPhi \phi(\vz) = \mC^\top \vd(\vz)$, as in Section~\ref{sec:method-regressor}.
The same predictions hold for maps with infinitely many coordinates, by the representer theorem \citep{scholkopf2001representer}.
The regressor fitted on a set of pairs is therefore given by
\begin{equation} \label{eq:app-solution}
    \mP = \mK^{-1},
    \qquad
    \mC = \mK^{-1} \mT,
\end{equation}
where $\mK$ is positive definite, since $\mD$ is positive semi-definite and $\lambda > 0$.
The rest of this appendix shows that the update gives these matrices on the kept and the new pairs.

\paragraph{Adding pairs.}
Let $\mP$ and $\mC$ be the solution on $s$ pairs.
With the $k_\text{new}$ new pairs and their kernel matrices $\mD_\times$ and $\mD_\text{new}$ (Equation~\ref{eq:update-kernels}), the targets become $\mT' = [\mT^\top, \mT_\text{new}^\top]^\top$ and the regularized kernel matrix becomes
\[
    \mK' =
    \begin{bmatrix}
        \mK & \mD_\times
        \\
        \mD_\times^\top & \mD_\text{new} + \lambda \mI
    \end{bmatrix}.
\]
The matrix $\mM$ of Equation~(\ref{eq:update-terms}) is the Schur complement of $\mK$ in $\mK'$, and is positive definite since $\mK'$ is \citep{golub2013matrix}.
With the errors $\mE$ and the matrix $\mU$ of the same equation, we show that
\begin{align}
    \mK'^{-1} &= \bar{\mP} + \mU \mM^{-1} \mU^\top, \label{eq:app-add-P} \\
    \mK'^{-1} \mT' &= \bar{\mC} - \mU \mM^{-1} \mE. \label{eq:app-add-C}
\end{align}
\begin{proof}
Since $\mK \mP = \mI$,
\[
    \mK' \bar{\mP} =
    \begin{bmatrix}
        \mI & \vzero
        \\
        \mD_\times^\top \mP & \vzero
    \end{bmatrix},
    \qquad
    \mK' \mU =
    \begin{bmatrix}
        \vzero
        \\
        - \mM
    \end{bmatrix},
\]
where the second block of $\mK' \mU$ is $\mD_\times^\top \mP \mD_\times - \mD_\text{new} - \lambda \mI = - \mM$.
Hence $\mK' \mU \mM^{-1} \mU^\top$ has a first block row of zeros and a second block row $- \mU^\top = [- \mD_\times^\top \mP, \mI]$, which cancels the second block row of $\mK' \bar{\mP}$:
\[
    \mK' \big( \bar{\mP} + \mU \mM^{-1} \mU^\top \big) =
    \begin{bmatrix}
        \mI & \vzero
        \\
        \vzero & \mI
    \end{bmatrix}.
\]
For the coefficients, $\bar{\mP} \mT' = \bar{\mC}$, and $\mU^\top \mT' = \mD_\times^\top \mP \mT - \mT_\text{new} = \mD_\times^\top \mC - \mT_\text{new} = - \mE$, so that multiplying the inverse by $\mT'$ gives $\mK'^{-1} \mT' = \bar{\mC} - \mU \mM^{-1} \mE$.
\end{proof}

\paragraph{Forgetting pairs.}
Let $\mP$ and $\mC$ be the solution on a set of pairs, split into the kept pairs $\mathrm{k}$ and the removed pairs $\mathrm{r}$.
With the kept pairs first,
\[
    \mP =
    \begin{bmatrix}
        \mP_{\mathrm{k}\mathrm{k}} & \mP_{\mathrm{k}\mathrm{r}}
        \\
        \mP_{\mathrm{r}\mathrm{k}} & \mP_{\mathrm{r}\mathrm{r}}
    \end{bmatrix}.
\]
Let $\mG$ be the columns of $\mP$ at the removed pairs, so that $\mG_\mathrm{r} = \mP_{\mathrm{r}\mathrm{r}}$, which is positive definite as a principal block of $\mP$.
We show that the matrices
\begin{align}
    \widetilde{\mP} &= \mP - \mG \mG_\mathrm{r}^{-1} \mG^\top, \label{eq:app-forget-P} \\
    \widetilde{\mC} &= \mC - \mG \mG_\mathrm{r}^{-1} \mC_\mathrm{r} \label{eq:app-forget-C}
\end{align}
are zero at the removed pairs, and that $\widetilde{\mP}_{\mathrm{k}\mathrm{k}} = \mK_{\mathrm{k}\mathrm{k}}^{-1}$ and $\widetilde{\mC}_\mathrm{k} = \mK_{\mathrm{k}\mathrm{k}}^{-1} \mT_\mathrm{k}$, the solution on the kept pairs only.
\begin{proof}
The columns of $\widetilde{\mP}$ at the removed pairs are $\mG - \mG \mG_\mathrm{r}^{-1} \mG_\mathrm{r} = \vzero$, and so are its rows, by symmetry.
Similarly, $\widetilde{\mC}_\mathrm{r} = \mC_\mathrm{r} - \mG_\mathrm{r} \mG_\mathrm{r}^{-1} \mC_\mathrm{r} = \vzero$.
The blocks $(\mathrm{k}, \mathrm{k})$ and $(\mathrm{k}, \mathrm{r})$ of $\mK \mP = \mI$ give
\begin{align*}
    \mK_{\mathrm{k}\mathrm{k}} \mP_{\mathrm{k}\mathrm{k}} + \mK_{\mathrm{k}\mathrm{r}} \mP_{\mathrm{r}\mathrm{k}} &= \mI, \\
    \mK_{\mathrm{k}\mathrm{k}} \mP_{\mathrm{k}\mathrm{r}} + \mK_{\mathrm{k}\mathrm{r}} \mP_{\mathrm{r}\mathrm{r}} &= \vzero.
\end{align*}
The second equation gives $\mK_{\mathrm{k}\mathrm{r}} = - \mK_{\mathrm{k}\mathrm{k}} \mP_{\mathrm{k}\mathrm{r}} \mP_{\mathrm{r}\mathrm{r}}^{-1}$, and the first one becomes
\[
    \mK_{\mathrm{k}\mathrm{k}} \big( \mP_{\mathrm{k}\mathrm{k}} - \mP_{\mathrm{k}\mathrm{r}} \mP_{\mathrm{r}\mathrm{r}}^{-1} \mP_{\mathrm{r}\mathrm{k}} \big) = \mK_{\mathrm{k}\mathrm{k}} \widetilde{\mP}_{\mathrm{k}\mathrm{k}} = \mI.
\]
For the coefficients, with $\mC = \mP \mT$,
\begin{align*}
    \widetilde{\mC}_\mathrm{k}
    &= \mP_{\mathrm{k}\mathrm{k}} \mT_\mathrm{k} + \mP_{\mathrm{k}\mathrm{r}} \mT_\mathrm{r} \\
    &\quad - \mP_{\mathrm{k}\mathrm{r}} \mP_{\mathrm{r}\mathrm{r}}^{-1} \big( \mP_{\mathrm{r}\mathrm{k}} \mT_\mathrm{k} + \mP_{\mathrm{r}\mathrm{r}} \mT_\mathrm{r} \big) \\
    &= \widetilde{\mP}_{\mathrm{k}\mathrm{k}} \mT_\mathrm{k}
    = \mK_{\mathrm{k}\mathrm{k}}^{-1} \mT_\mathrm{k}.
\end{align*}
\end{proof}

\paragraph{Combined update.}
The update of Section~\ref{sec:optimization-updates} adds the new pairs, then forgets the $r$ pairs from the matrices obtained after the addition.
\begin{proof}
After the addition, by Equations~(\ref{eq:app-add-P}) and~(\ref{eq:app-add-C}), the regressor is given by
\[
    \mP' = \bar{\mP} + \mU \mM^{-1} \mU^\top,
    \qquad
    \mC' = \bar{\mC} - \mU \mM^{-1} \mE.
\]
Since $\bar{\mP}$ is symmetric, the columns of $\mP'$ and the rows of $\mC'$ at the forgotten pairs are the matrices $\mG$ and $\mH$ of Equation~(\ref{eq:update-gh}):
\begin{align*}
    \bar{\mP}_\mathrm{r}^\top + \mU \mM^{-1} \mU_\mathrm{r}^\top &= \mG, \\
    \bar{\mC}_\mathrm{r} - \mU_\mathrm{r} \mM^{-1} \mE &= \mH.
\end{align*}
Forgetting these pairs with Equations~(\ref{eq:app-forget-P}) and~(\ref{eq:app-forget-C}) thus gives $\mP' - \mG \mG_\mathrm{r}^{-1} \mG^\top$ and $\mC' - \mG \mG_\mathrm{r}^{-1} \mH$, which, with the expressions of $\mP'$ and $\mC'$ above, are the update of Equations~(\ref{eq:update-P}) and~(\ref{eq:update-C}).
Since $\mP'$ and $\mC'$ are the solution on the current and the new pairs, and forgetting keeps the solution on the remaining pairs, the update gives the solution~(\ref{eq:app-solution}) on the kept and the new pairs.
\end{proof}

%% file: figures/g_update.tex
\begin{tikzpicture}[
    lb/.style={font=\scriptsize, align=center},
    op/.style={font=\large},
]
    \def\S{2.4}  %
    \def\K{0.5}  %
    \def\R{0.4}  %

    \fill[gray!20] (0, 0) rectangle (\S, \S);
    \fill[figrejected!25] (0, \S-\R) rectangle (\S, \S);
    \fill[figrejected!25] (0, 0) rectangle (\R, \S);
    \fill[white] (0, 0) rectangle (\S, \K);
    \fill[white] (\S-\K, 0) rectangle (\S, \S);
    \draw (0, 0) rectangle (\S, \S);
    \draw[gray] (0, \K) -- (\S, \K); \draw[gray] (\S-\K, 0) -- (\S-\K, \S);
    \draw[gray] (0, \S-\R) -- (\S, \S-\R); \draw[gray] (\R, 0) -- (\R, \S);
    \node[lb] at (\S-\K/2, \K/2) {$\mathbf{0}$};
    \node[lb] at (\S/2, -0.3) {$\bar{\mP}$};
    \node[lb, anchor=east, text=figrejected] at (-0.05, \S-\R/2) {$r$ forgotten};
    \node[lb, anchor=east] at (-0.05, \K/2) {$k_\text{new}$ new};

    \node[op] at (\S+0.4, \S/2) {$+$};

    \begin{scope}[xshift=\S cm + 0.8cm]
        \fill[figdraft!25] (0, 0) rectangle (\K, \S); \draw (0, 0) rectangle (\K, \S);
        \node[lb] at (\K/2, -0.3) {$\mU$};
        \fill[figdraft!45] (\K+0.15, \S/2-\K/2) rectangle (2*\K+0.15, \S/2+\K/2); \draw (\K+0.15, \S/2-\K/2) rectangle (2*\K+0.15, \S/2+\K/2);
        \node[lb] at (1.5*\K+0.15, \S/2-\K/2-0.3) {$\mM^{-1}$};
        \fill[figdraft!25] (2*\K+0.3, \S/2-\K/2) rectangle (2*\K+0.3+\S, \S/2+\K/2); \draw (2*\K+0.3, \S/2-\K/2) rectangle (2*\K+0.3+\S, \S/2+\K/2);
        \node[lb] at (2*\K+0.3+\S/2, \S/2-\K/2-0.3) {$\mU^\top$};
        \node[lb] at (\K+0.15+\S/2, \S+0.3) {adds the new pairs (rank $k_\text{new}$)};
    \end{scope}

    \node[op] at (2*\S+2*\K+1.5, \S/2) {$-$};

    \begin{scope}[xshift=2*\S cm + 2*\K cm + 1.9cm]
        \fill[figrejected!25] (0, 0) rectangle (\R, \S); \draw (0, 0) rectangle (\R, \S);
        \node[lb] at (\R/2, -0.3) {$\mG$};
        \fill[figrejected!45] (\R+0.15, \S/2-\R/2) rectangle (2*\R+0.15, \S/2+\R/2); \draw (\R+0.15, \S/2-\R/2) rectangle (2*\R+0.15, \S/2+\R/2);
        \node[lb] at (1.5*\R+0.15, \S/2-\R/2-0.3) {$\mG_\mathrm{r}^{-1}$};
        \fill[figrejected!25] (2*\R+0.3, \S/2-\R/2) rectangle (2*\R+0.3+\S, \S/2+\R/2); \draw (2*\R+0.3, \S/2-\R/2) rectangle (2*\R+0.3+\S, \S/2+\R/2);
        \node[lb] at (2*\R+0.3+\S/2, \S/2-\R/2-0.3) {$\mG^\top$};
        \node[lb] at (\R+0.15+\S/2, \S+0.3) {removes the forgotten pairs (rank $r$)};
    \end{scope}

    \node[op] at (3*\S+2*\K+2*\R+2.7, \S/2) {$=$};

    \begin{scope}[xshift=3*\S cm + 2*\K cm + 2*\R cm + 3.1cm]
        \fill[gray!20] (0, 0) rectangle (\S, \S);
        \fill[figdraft!12] (0, 0) rectangle (\S, \K);
        \fill[figdraft!12] (\S-\K, 0) rectangle (\S, \S);
        \fill[white] (0, \S-\R) rectangle (\S, \S);
        \fill[white] (0, 0) rectangle (\R, \S);
        \draw (0, 0) rectangle (\S, \S);
        \draw[gray] (0, \K) -- (\S, \K); \draw[gray] (\S-\K, 0) -- (\S-\K, \S);
        \draw[gray] (0, \S-\R) -- (\S, \S-\R); \draw[gray] (\R, 0) -- (\R, \S);
        \node[lb] at (\R/2, \S-\R/2) {$\mathbf{0}$};
        \node[lb] at (\S/2, -0.3) {new $\mP$};
        \node[lb, anchor=west, text=figrejected] at (\S+0.05, \S-\R/2) {$r$ forgotten};
        \node[lb, anchor=west] at (\S+0.05, \S/2-\R/2) {kept and new\\pairs};
    \end{scope}
\end{tikzpicture}